\documentclass[10pt,twocolumn,letterpaper]{article}

\usepackage[pagenumbers]{cvpr} 

\newcommand{\ours}{GPS-VLA\xspace}

\usepackage{microtype}

\makeatletter
\renewcommand\paragraph{\@startsection{paragraph}{4}{\z@}{.5em \@plus .2em \@minus .1em}{-1em}{\normalfont\normalsize\bfseries}}
\makeatother

\definecolor{cvprblue}{rgb}{0.21,0.49,0.74}
\usepackage{multibib}
\makeatletter
\let\GPS@savedLN\@LN
\let\@LN\@gobbletwo
\newcites{App}{Additional References}
\let\@LN\GPS@savedLN
\makeatother
\usepackage[pagebackref,breaklinks,colorlinks,allcolors=cvprblue]{hyperref}
\usepackage{float}
\def\confName{CVPR}
\def\confYear{2027}

\title{GPS-VLA: Grounded Perceptual and Symbolic Memory for Vision-Language-Action Models}

\author{%
Kumar Manas$^{1}$ \qquad Sanjay Haresh$^{2}$ \qquad Pankhuri Vanjani$^{3}$ \qquad Zhuoyue Li$^{3}$\\
Rudolf Lioutikov$^{3,4}$ \qquad Georgia Chalvatzaki$^{1,4,5}$\\[0.6em]
\normalsize $^{1}$PEARL Lab, Department of Computer Science, Technical University of Darmstadt, Germany \quad $^{2}$Qualcomm AI Research$^{\dagger}$\\
\normalsize $^{3}$Intuitive Robots Lab, Karlsruhe Institute of Technology (KIT), Germany\\
\normalsize $^{4}$Robotics Institute Germany (RIG) \quad $^{5}$Hessian.AI, Darmstadt, Germany
}

\begin{document}
\twocolumn[{%
\renewcommand\twocolumn[1][]{#1}%
\maketitle
\begin{center}
    \centering
    \includegraphics[width=1\linewidth]{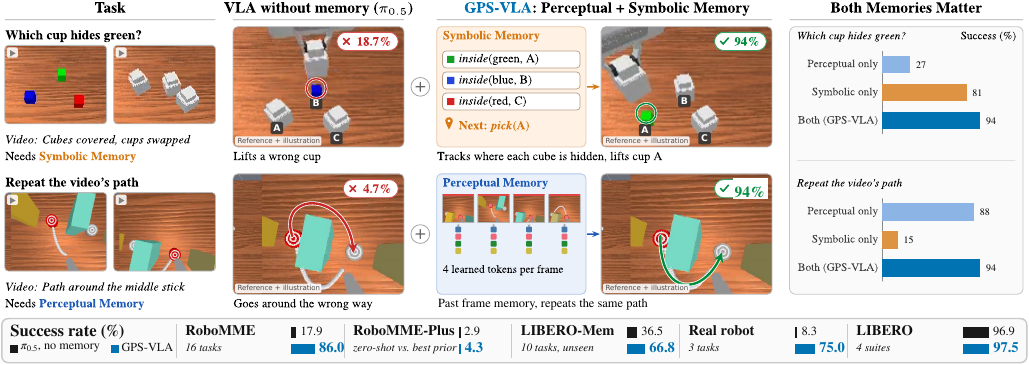}
    \captionof{figure}{\textbf{Overview of \ours}. \ours solves long-horizon, memory-dependent tasks requiring both fine-grained perceptual memory and high-level symbolic memory. As we can see, finding which cup hides the cube requires symbolic memory, whereas following a path requires finer perceptual memory. We show that clever conditioning and strong grounding help \ours achieve high performance across varying memory-dependent tasks. Illustrated tasks: \textit{VideoUnmaskSwap} (top) and \textit{RouteStick} (bottom) from the RoboMME benchmark.}
    \label{fig:teaser}
\end{center}
}]
{\renewcommand{\thefootnote}{\fnsymbol{footnote}}\footnotetext[2]{Qualcomm AI Research is an initiative of Qualcomm Technologies, Inc.}}
\begin{abstract}
Vision-Language-Action (VLA) models have recently made significant progress in manipulation tasks; however, they still struggle with multi-stage, long-horizon, and non-Markovian tasks. These tasks require memory beyond current observations, often requiring the retention of both fine-grained visual information from past observations and task-specific knowledge accumulated across events. Existing approaches use keyframes, context-window scaling, textual memory, or explicit records, and some combine multiple representations. However, combining these representations does not guarantee that both effectively contribute to action generation: task-level descriptions may lack the spatial grounding needed for precise actions, while naive integration of textual history can degrade performance. We argue that these complementary requirements are best addressed through memory pathways that serve different functional roles. In this work, we introduce GPS-VLA, a dual-memory design that equips pretrained VLA policies with complementary perceptual and symbolic memory. Perceptual memory provides a compressed visual history of the entire episode and directly modulates action execution. In contrast, symbolic memory provides a structured task-state representation and semantic relationships to capture past events and track progress that perceptual memory may not explicitly represent.  A training-only goal-cell loss makes the policy act on the symbolic records rather than merely receive them. Extensive real-world, simulation, and OoD experiments validate GPS-VLA's effectiveness in long-horizon, memory-dependent manipulation tasks. Project page: \url{https://kumarmanas.github.io/GPS-VLA/}

\end{abstract}    
\vspace{-10pt}
\section{Introduction}
\label{sec:intro}

Recent advances in robotic manipulation have shown impressive progress in generalist robots~\cite{pi_0.5,pi0,rt1}. Large imitation learning datasets and architectural advances enable Vision-Language-Action (VLA) models to ground diverse manipulation instructions in visual perception and generate appropriate actions across varied scenarios. 
However, these policies largely act on either current or a short time-slice of observations without a mechanism to retain past information. This, in turn, significantly hampers their ability to perform long-horizon non-Markovian tasks. 
For example, consider a robot clearing a table of several similar-looking objects into opaque containers. Once the robot places an object, it disappears from view. The robot must remember which container holds which object, which objects have already been cleared, and what to do next. To grasp and place precisely, it has to retain fine-grained visual information about the objects, the containers, and how the scene has changed. 

One way to achieve this would be to keep the whole visual history of frames in memory and condition the policy on them. This, unfortunately, is not scalable as it is very compute-heavy~\cite {Hamlet}. Moreover, conditioning the policy on the full history of frames opens it up to learning spurious correlations~\cite{Spurious_corelation}. Other ways to circumvent spurious correlations include compressing long histories into a small number of tokens~\cite{ttm,Hamlet,memoryvla}, which usually degrades performance and/or introduces hard-to-train auxiliary objectives~\cite{aux_loss_perceptual}.

Another way to impart long-horizon memory to VLA policies is to use text-based symbolic memory representation~\cite{haresh2026notestoself,mem,robomme}. This involves saving task relevant information in a symbolic representation that is easy to save and retrieve for the VLA. Symbolic representations, while efficient, are lossy by design and trade fine-grained visual information for high level sub-task and scene information. This may allow the model to learn shortcuts by relying on sub-goal ordering instead of the visual information. 
Visual history thus provides fine-grained context but not task progress, while symbolic memory tracks task state but lacks the appearance and geometry needed for precise manipulation. We therefore posit that long-horizon, non-Markovian tasks need both of these complementary forms of memory (\cref{fig:teaser}).

To this end, we propose \ours, a dual-memory scheme along with a split conditioning mechanism for the VLA.
Perceptual memory is a compressed replay of episodes. We use the perceptual memory tokens to condition the action expert directly via FiLM~\cite{perez2018film} conditioning layers.
Second, the symbolic memory tracks task state as discrete records, such as what is held, what hides which object, and which goal comes next, so the policy can act on information that is no longer visible. Symbolic memory is passed through the language backbone along with instruction as additional memory conditioning.
Third, having the records is not enough if the policy ignores them, so we add a goal-cell loss, used only in training, where the action expert learns to predict where the current goal is in the image. 

In summary, our \textit{contributions} are: 1) We propose \ours, a dual-memory VLA in which compressed perceptual memory modulates the action expert, while discrete symbolic records, written without an external reasoning module, enter the language prefix. 2) We introduce a training-only goal-cell loss that makes the policy act on symbolic records rather than only receive them, with no inference cost. 3) We conduct comprehensive evaluations in both simulation and real-world tasks, demonstrating that the two memories are complementary and that \ours achieves state-of-the-art performance among memory-augmented VLAs with the same memory budget.

\section{Related Work}
\label{sec:related_Work}
\textbf{Memory for VLA Policies.} Learned robot policies trained on large and diverse robot data can lead to generalist manipulation capabilities~\cite{lbmtri2025,pi_0.5,pi0}. 
Vision-Language-Action (VLA) policies~\cite{rt1,Hamlet,ponderpounce,memoryvla,helm,t2mem,palme,rt2,gr00tn1,openvla} leveraging pre-trained VLMs fine-tuned on robotics data are a popular instantiation of this research direction.
Current SOTA VLA models mostly use only the current observation~\cite{openvla,lbmtri2025,pi_0.5,pi0,gr00tn1} as input and lack any memory mechanisms leading to stateless policies. As deployment progresses, they must work with longer, partially observable states~\cite{KAELBLING}, where the information needed to act may be present in past observations. This makes it important to reuse and preserve visual history ~\cite{masurvey,Hamlet,memoryvla}. Earlier attempts started with recurrent memory efforts~\cite{robomamba,mtil,recurrnetMultiTask} and retriever type memory~\cite{memer,eventvla} but resulted in hard to scale models. A recent set of works use the prior history of observations, but compute and inference latency overhead limit its use for longer horizons. To solve this, compression-based methods map history into a learned latent representation~\cite{memoryvla,nativemem,contextvla,recat}; ReCAT~\cite{recat}, for instance, updates a compact recurrent state with Mamba-2 layers to recall, count, and time events. Heuristic-based methods, such as retrieving keyframes from history~\cite{memer,bpp} or representing memory as natural language~\cite{haresh2026notestoself}, have also been tried with varying levels of success. Recent works also explore structured representations in VLA policies, including symbolic action primitives~\cite{nsvla} and object-centric temporal representations~\cite{libero_mem}. We posit that it is not an either or question and we require both perceptual and symbolic memory along with strong grounding for a strong memory-augmented VLA. Closest to this view, MEM~\cite{mem} pairs a short-horizon video memory with a long-horizon memory written as text, and MemoryVLA~\cite{memoryvla} keeps perceptual and cognitive tokens in a learned memory bank. \ours differs in three respects: its perceptual memory covers the whole episode, its task state is held in structured records rather than free text or latent tokens, and a goal-cell loss grounds these records in the action representation.

\textbf{Symbolic and Structured Representations.} A long line of work represents the robot's world through explicit, structured abstractions rather than raw observations, from 3D scene graphs queried by language models~\cite{armeni20193d, hughes2022hydra, gu2024conceptgraphs, werby2024hierarchical, rana2023sayplan} to language-model planners that call pretrained skills, write programs, or maintain an explicit world state~\cite{ahn2022saycan, huang2022inner, liang2023code, singh2022progprompt, Statler}. Recent systems bring explicit state to VLA policies, but at the cost of a stack of additional models. Pigey~\cite{galanti2026addressing} orchestrates a frozen VLA with a persistent task state and verified subgoals. Ledger~\cite{ledger} pairs an in-policy frame memory with an object ledger built by a SAM3 tracker and a 30B VLM captioner, but the ledger is read only by an LLM planner, so the policy receives a subgoal and never the state itself. ECoMEM~\cite{ecomem} conditions the VLA on records through a learned reader, an interface we adopt, but writes them with an open-vocabulary detector and a SAM2 tracker, gives the policy no perceptual memory, and does not supervise the policy to use the records. \ours follows the direction of exposing structured state to the policy itself, but differs in two respects: its symbolic records are complemented by a perceptual memory that retains the fine-grained appearance and geometry that symbols abstract away, and a training-only goal-cell loss grounds the frontier goal in the action representation, so that the policy leverages the records rather than merely receiving them.






\section{GPS-VLA: Grounded Perceptual and Symbolic Memory}
\label{sec:method}

\begin{figure*}
    \centering
    \includegraphics[width=1\linewidth]{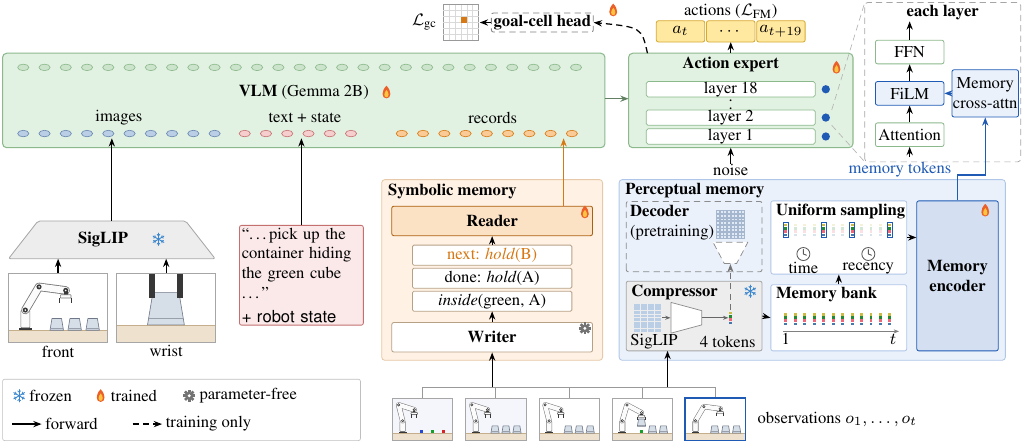}
\caption{\textbf{\ours.} A $\pi_{0.5}$ VLA with two memories built from the same observations. The \emph{symbolic memory} (orange, \cref{subsec:symbolic_mem}) is updated from the robot's observations by a parameter-free writer and read by a learned reader as one token per record in the language prefix. The \emph{perceptual memory} (blue,\cref{subsec:Perceptual_Mem}) compresses every frame into four tokens with a frozen encoder that was pretrained to reconstruct
its input; frames sampled uniformly over the whole episode, stamped with their time and recency, condition every layer
of the action expert through memory cross-attention and FiLM. A goal-cell head (dashed, \cref{subsec:goal_cell_loss}) is used only in training. Regardless of episode length, the perceptual memory token is fixed to 512.}
\label{fig:architecture}
\vspace{-15pt}
\end{figure*}

\subsection{Problem Formulation}
\label{subsec:Preliminaries}
We formulate robotic manipulation as a sequential decision-making problem. At each timestep $t$, the robot receives an observation $o_t=(I_t,q_t)$, consisting of RGB camera images $I_t$ and its proprioceptive state $q_t$, along with a language instruction $\ell$. A VLA policy models $\pi(\mathbf{A}_t\mid o_t,\ell)$, where $\mathbf{A}_t=[a_t,a_{t+1},\dots,a_{t+H-1}]$ is a chunk of $H$ future actions and each $a_t$ comprises an arm and a binary gripper command. \ours uses $\pi_{0.5}$ with action expert trained via flow matching~\cite{flowMatching} as the base model.
 
We consider tasks under partial observability, where the current observation is insufficient to determine the correct action. This requires the policy to be conditioned on the history $h_t=(o_{0:t},\ell)$ and modeled as $\pi(\mathbf{A}_t\mid h_t)$. We call such tasks \emph{memory-dependent}: a policy modeling $\pi(\mathbf{A}_t\mid o_t,\ell)$ cannot solve them, but a policy modeling $\pi(\mathbf{A}_t\mid o_{0:t},\ell)$ can. Since conditioning on the raw history is impractical over long episodes, we approximate $\pi(\mathbf{A}_t\mid h_t)$ by $\pi_\theta(\mathbf{A}_t\mid o_t,\ell,\mathcal{M}_t)$, where the memory $\mathcal{M}_t$ is a compact summary of $h_t$ computed causally from past observations. In our method, $\mathcal{M}_t$ consists of a perceptual memory $\mathcal{M}^{p}_t$ (\cref{subsec:Perceptual_Mem}) and a symbolic memory $\mathcal{M}^{s}_t$ (\cref{subsec:symbolic_mem}). \cref{fig:architecture} provides an overview of the \ours architecture.
\subsection{Perceptual memory}
\label{subsec:Perceptual_Mem}
The perceptual memory $\mathcal{M}^{p}_t$ aims to preserve the visual evolution of an episode while maintaining a fixed representation budget, independent of episode length. Unlike \citet{robomme}, we use a learned compressor, pretrained with a feature-reconstruction objective, to encode each frame into four tokens rather than a max-pooled embedding. We further use a temporal encoding that separates absolute time from recency, and instruction-conditioned gating to modulate the memory tokens.

\paragraph{Frame encoding and compression.}
Each incoming front-camera frame is encoded once using the frozen image encoder of $\pi_{0.5}$, comprising the SigLIP vision tower and its projection to the language-model feature dimension. The resulting $16\times16$ image tokens are average-pooled over non-overlapping $2\times2$ neighborhoods, yielding an $8\times8$ grid of 64 tokens, denoted by $\mathbf{F}_i\in\mathbb{R}^{64\times2048}$.

To obtain a compact representation, we use a lightweight 5.5M-parameter query-based compressor similar to the Perceiver architecture~\cite{jaegle2021perceiver}:
\begin{equation}
    \begin{aligned}
      \mathbf{X}_i &= \operatorname{LN}(\mathbf{F}_i)\,\mathbf{W}_{\mathrm{in}} + \boldsymbol{\psi}(\mathbf{U}),
        \qquad \mathbf{X}_i \in \mathbb{R}^{64\times 512},\\
      \mathbf{Z}_i &= g(\mathbf{Q}, \mathbf{X}_i),
        \qquad \mathbf{Z}_i \in \mathbb{R}^{4\times 2048},
    \end{aligned}
  \end{equation}
where $\operatorname{LN}$ denotes layer normalization, $\mathbf{W}_{\mathrm{in}}\in\mathbb{R}^{2048\times512}$ is a learned projection, $\boldsymbol{\psi}(\mathbf{U})$ is a learned embedding of the 2D patch coordinates $\mathbf{U}=[\mathbf{u}_1,\ldots,\mathbf{u}_{64}]$, and $\mathbf{Q}\in\mathbb{R}^{4\times512}$ contains four learned queries. The function $g$ cross-attends the queries to the 64 patches with eight heads, refines them through a residual connection, layer normalization, and an MLP, and projects them back to 2048 dimensions. Each frame is thus represented by four tokens, $\mathbf{z}_{i1},\ldots,\mathbf{z}_{i4}$, instead of the original 256 image tokens.

\paragraph{Compressor pretraining.}
We pretrain the compressor as a feature-reconstruction autoencoder before incorporating it into the policy. 
Given the compressed tokens, a decoder comprising 64 learned queries, augmented with their corresponding spatial coordinate embeddings, cross-attends to the compressed representation to reconstruct the original 64 patch features. We optimize a combination of mean squared error and cosine similarity losses, computed on normalized features: $\mathcal{L}_{\mathrm{comp}} = \mathcal{L}_{\mathrm{MSE}}\big(\operatorname{norm}(\hat{\mathbf{F}}_i), \operatorname{norm}(\mathbf{F}_i)\big) + 1 - \operatorname{CosSim}\big(\operatorname{norm}(\hat{\mathbf{F}}_i), \operatorname{norm}(\mathbf{F}_i)\big)$, where $\hat{\mathbf{F}}_i$ denotes the reconstructed patch features and $\operatorname{norm}(\mathbf{f}) = \left(\mathbf{f}-\mu(\mathbf{f})\right)/\sigma(\mathbf{f})$ is a parameter-free normalization applied to each patch feature independently, with $\mu(\mathbf{f})$ and $\sigma(\mathbf{f})$ being the mean and standard deviation over its 2048 channels. Unlike the layer normalization inside the compressor, it has no learned parameters. Both objectives receive equal weight. 
After pretraining, we discard the decoder and freeze the compressor parameters during policy training, retaining only the 5.5M-parameter encoder. Details are in Appendix B.

\paragraph{Spatial encoding.}
The coordinate embedding $\boldsymbol{\psi}(\mathbf{U})$ enters only the compressor's input and is not retained in the compressed tokens. For each compressed token, we therefore compute a spatial positional encoding $\mathbf{s}_{ik}$ as the attention-weighted sum of the fixed sine--cosine encodings of the 64 input patch positions, with the attention weights averaged across the eight heads:
\begin{equation}
    \begin{aligned}
      \alpha_{ikj} &= \frac{1}{8}\sum_{h=1}^{8} A^{(h)}_{ikj}, \qquad \sum_{j=1}^{64}\alpha_{ikj} = 1,\\
      \mathbf{s}_{ik} &= \sum_{j=1}^{64} \alpha_{ikj}\,\boldsymbol{\phi}_{\mathrm{spatial}}(\mathbf{p}_j),
      \qquad \mathbf{s}_{ik} \in \mathbb{R}^{512},
    \end{aligned}
\end{equation}
where $A^{(h)}_{ikj}$ is the attention weight from the $k$-th query to the $j$-th patch in head $h$, $\mathbf{p}_j$ is the grid position of patch $j$, and $\boldsymbol{\phi}_{\mathrm{spatial}}$ is the fixed 512-dimensional sine--cosine encoding of that position. Following Dai \etal~\cite{robomme}, we instantiate $\boldsymbol{\phi}_{\mathrm{spatial}}$ as the spatial component of its M-RoPE-style spatiotemporal encoding~\cite{wang2024qwen2vl,yao2025timechat}. The resulting encoding summarizes the locations of the patches attended to by each query, rather than assigning the compressed token a single grid position. We retain the $\mathbf{s}_{ik}$ alongside the visual token $\mathbf{z}_{ik}$ for the positional conditioning of the policy.

\paragraph{Uniform episode-level retention.}
To maintain a bounded memory representation over arbitrarily long episodes, we retain a fixed budget of 128 frames sampled uniformly across the complete frame archive. The selected frames always include the first and current observations, while the sampling stride increases as the episode progresses. We retain all the frames in memory and repeatedly re-sample 128-frame subsets at each timestep.
The resulting perceptual memory is $\mathcal{M}^{p}_t = \operatorname{Concat}_{i \in \mathcal{S}_t} \mathbf{Z}_i$ with $|\mathcal{S}_t|\le 128$, where $\mathcal{S}_t$ denotes the uniformly distributed set of selected frames. Since each frame contributes four tokens, the memory has a fixed budget of $128 \times 4 = 512$ visual tokens, independently of the episode length. For episodes shorter than 128 frames, we keep all frames and mask the unused tokens. We keep the budget at 512 tokens, as in RoboMME~\cite{robomme}, for a fair comparison.

\paragraph{Dual-clock temporal encoding.}

For each retained frame $i$ at the current timestep $t$, we encode its temporal position using two references: its absolute frame index $i$ and its logarithmic age relative to the current observation, $\tau_{i,t} = \log(1+t-i)$. We use separate sinusoidal encodings for the absolute index and logarithmic age. The former preserves the frame's position within the episode, while the latter encodes its recency. Recent observations have finer resolution, and older ones have coarser resolution. Together with the spatial encoding $\mathbf{s}_{ik}$, these form the positional representation associated with each compressed visual token.

\paragraph{Instruction-conditioned action modulation.}
The 512 position and temporal-aware memory tokens are mapped to the action expert's feature dimension $d_a{=}1024$ using a lightweight encoder (7.4M parameters). We further condition this representation on the task instruction. Each memory token is scored against the instruction tokens, and the sigmoid of its maximum matching score gates a residual update to the token representation. This allows the encoder to adapt the visual history to the current manipulation instruction while preserving the original features.

The resulting memory $\mathbf{M}\in\mathbb{R}^{512\times d_a}$ modulates all 18 layers of the action expert. At layer $l$, the action tokens $\mathbf{h}_l$ attend to $\mathbf{M}$ using grouped-query attention~\cite{ainslie2023gqa}, with four query heads sharing a single key/value head, i.e., half the query heads of the action expert. The attended features are then projected to scale and shift parameters which modulate the RMS-normalized hidden states entering the feed-forward block (FiLM~\cite{perez2018film}):
\begin{equation}
\begin{aligned}
\mathbf{m}_l &= \operatorname{Attn}(\mathbf{h}_l,\mathbf{M}), \qquad
[\boldsymbol{\gamma}_l;\boldsymbol{\beta}_l] = \mathbf{W}_l\mathbf{m}_l, \\
\mathbf{h}'_l &= (1+\boldsymbol{\gamma}_l)
\odot \operatorname{RMSNorm}(\mathbf{h}_l)
+\boldsymbol{\beta}_l .
\end{aligned}
\label{eq:modulation}
\end{equation}
The modulation is applied to the normalized branch (the original residual skip connection is left untouched). The projections $\mathbf{W}_l$ are initialized near zero which gives us neutral memory modulation and preserves the pretrained $\pi_{0.5}$ policy at the start of training. This allows the model to learn how the historical visual information should modulate the action. The memory blocks add 85M parameters. The perceptual memory is only injected into the action expert and does not enter the language-model prefix. Additionally, $\mathbf{M}$ is computed once per policy query and reused across the flow-matching integration steps, avoiding repeated memory encoding during action generation.

\subsection{Symbolic Memory}
\label{subsec:symbolic_mem}
Perceptual memory stores the visual history of an episode. Symbolic memory instead maintains a compact task state: which objects are related, which interactions have occurred, and which goals remain. For example, it can retain that the green object is inside container A even after both are moved out of view. We represent this information as a bounded set of records, update it from observations, and feed it directly to the VLA policy via a learned reader module.

\paragraph{Task state.}
Each record describes a goal, an object relation and state, a scene belief, or an observed event. It stores a predicate (the relation or event), identifiers for the entities involved, whether the task fact currently holds, whether the corresponding event has been confirmed, and the confidence and age of its supporting evidence. Goal records additionally store their status and spatial location. Each object receives a persistent identifier when first observed, allowing different records to refer to the same object throughout an episode. Together, the goal records form an ordered plan, marking completed goals, the current goal (\emph{frontier}), and subsequent goals (\emph{blocked}).

\paragraph{Maintaining task state.}
The writer in  \cref{fig:architecture} creates and updates records using object detections and gripper interactions. Its recognizer uses only observations available to the policy: the front-view image, end-effector pose, and gripper opening, together with fixed camera calibration. We localize objects by thresholding their known colors in the calibrated front-view image and assigning each detection to a grid cell. This provides coarse spatial localization using visual observations rather than simulator-provided segmentation masks, object poses, or contact signals.

Beliefs accumulate evidence through log-odds updates~\cite{log_odd}. Established relations therefore persist through temporary occlusion rather than being discarded when an object disappears from view. Events are stored once confirmed, and the current goal advances only when its completion is observed. The goal sequence is a task-specific template selected from the language instruction. When a video demonstration specifies the task, the same recognizer processes it and uses detected events to fill the template. On LIBERO-Mem, the recognizer relies on proprioception alone. The writer uses deterministic recognition and update rules, while the reader and VLA policy are learned components.

\paragraph{Policy conditioning.}
The reader in \cref{fig:architecture}  converts each record into a token for the VLA. It sums the embeddings of a record's fields, applies layer normalization, and processes the records as a set using two Transformer blocks without positional embeddings. During training, entity identifiers are randomly permuted to prevent the reader from associating fixed identifiers with particular objects. A linear projection maps each record to a 2048-dimensional token, which is appended to the $\pi_{0.5}$ language-model prefix. 
\subsection{Goal Cell Loss: Grounding Symbolic Goals in the Action Representation}
\label{subsec:goal_cell_loss}
As we show in \cref{subsec:failure}, the learned policy can act on the wrong object even when the memory identifies the correct target due to lack of grounding.
We therefore introduce an auxiliary spatial prediction loss to supervise the action representation with the target location stored in the frontier goal record. Specifically, a learned linear projection maps the action expert representation at the first action token, $\mathbf{h}^{a_1}$, to 256 logits, which are normalized to obtain a distribution over the $16{\times}16$ SigLIP patch grid: $p=\operatorname{softmax}(\mathbf{W}_{\text{gc}}\mathbf{h}^{a_1}),$ where \(\mathbf{W}_{\text{gc}}\in\mathbb{R}^{256\times d_a}\) is a learned projection. Both the grid and the record locations are defined in the front-view image.
The center of the frontier goal cell is mapped to continuous coordinates on the $16{\times}16$ patch grid, clipped to the grid boundaries. The target distribution $y$ is constructed by assigning bilinear weights to the surrounding patch centers. When multiple goals are on the frontier, their target distributions are averaged. We apply this auxiliary loss only to frames containing a frontier goal, excluding approximately 25\% of training frames. The objective becomes
\begin{equation}
\mathcal{L}=\mathcal{L}_{\text{FM}}+\lambda\,\mathbf{1}_{\text{goal}}\,\mathcal{L}_{\text{gc}},
\qquad
\mathcal{L}_{\text{gc}}=-\sum_{c=1}^{256} y_c\log p_c,
\label{eq:goalcell}
\end{equation}
where $\mathcal{L}_{\text{FM}}$ is the flow-matching loss, $\mathbf{1}_{\text{goal}}$ indicates frames with a frontier goal, and $\lambda$ is increased linearly from 0 to 0.1 over the first 500 updates. The prediction head is not used during inference. Prior work has used auxiliary spatial targets to train VLAs to predict object locations as intermediate representations~\cite{zawalski2024robotic}. In contrast, our target is derived from the frontier goal record rather than a detector or annotation, directly linking spatial supervision of the action representation to the task state maintained in symbolic memory. More implementation details are provided in the Appendix.

\section{Experiments}
\label{sec:experiment}
\begin{table*}[t]
  \centering
  \setlength{\tabcolsep}{2.5pt}
  \resizebox{\linewidth}{!}{%
  \begin{tabular}{lr|rrrr|rrrr|rrrr|rrrr|r}
\toprule
     & & \multicolumn{4}{c|}{Counting (temporal)} & \multicolumn{4}{c|}{Permanence (spatial)} & \multicolumn{4}{c|}{Reference (object)} & \multicolumn{4}{c|}{Imitation (procedural)} &
  \\
    Method & Params & BF & PX & SX & SC & VU & BU & VUS & BUS & PH & VR & VPB & VPO & MC & IP & PL & RS & Avg \\
    \midrule
    \multicolumn{19}{l}{\emph{(a) benchmark demonstrations only}}\\
    $\pi_{0.5}$~\cite{robomme} & 3.4B & 30.0 & 42.9 & 35.6 & 6.7 & 20.4 & 22.2 & 18.7 & 6.7 & 11.3 & 0.4 & 31.1 & 25.8 & 26.0 & 1.6 & 2.9 & 4.7 & 17.9 \\
    FrameSamp+Modul~\cite{robomme} & 3.4B & 39.6 & 87.3 & 92.0 & 42.0 & 32.7 & 25.1 & 24.4 & 18.2 & 22.9 & 30.4 & 60.0 & 32.0 & 77.8 & 7.6 & 53.6 & 66.7 & 44.5 \\
    MemER~\cite{memer} & 7.8B & 56.7 & 79.3 & 59.3 & 0.0 & 81.3 & 72.0 & 38.0 & 21.3 & 70.7 & 25.3 & 30.0 & 26.0 & 82.7 & 6.7 & 16.7 & 12.0 & 42.4 \\
    T$^2$Mem~\cite{t2mem} & 3.4B & 60.7 & 91.3 & 90.7 & 70.0 & 88.0 & 59.3 & 29.3 & 20.0 & 50.7 & 38.7 & 35.3 & 30.0 & 80.7 & \textbf{36.0} & 50.0 & \textbf{78.7} & 56.8 \\
    PonderPounce~\cite{ponderpounce} & 12.6B & 50.7 & 93.3 & 72.0 & \textbf{82.7} & 94.7 & \textbf{97.3} & 25.3 & 34.0 & \textbf{85.3} & 40.7 & \textbf{83.3} & 79.3 & 81.3 &
    6.0 & 12.7 & 34.7 & 60.8 \\
      \ours (Ours) & 3.4B & \textbf{78.7} & \textbf{99.3} & \textbf{94.7} & 68.7 & \textbf{96.0} & 95.3 & \textbf{88.7} & \textbf{88.0} & 77.3 & \textbf{81.3} & 82.7 & \textbf{85.3} &
  \textbf{83.3} &
    14.0 & \textbf{60.0} & 50.0 & \textbf{77.7}$\pm$0.3 \\

  \midrule
\multicolumn{19}{l}{\emph{(b) additional generated data}}\\
    FrameSamp+Modul~\cite{robomme,ponderpounce} (9$\times$ data) & 3.4B & -- & -- & -- & -- & -- & -- & -- & -- & -- & -- & -- & -- & -- & -- & -- & -- & 57.9 \\
    PonderPounce~\cite{ponderpounce} (9$\times$ data) & 12.6B & 74.0 & 98.0 & 93.3 & 60.0 & 96.7 & \textbf{100.0} & 73.3 & 50.7 & \textbf{92.7} & \textbf{88.7} & \textbf{92.0} &
  \textbf{97.3} & \textbf{93.3} & 18.7 & 25.3 & 54.7 & 75.5 \\
    \ours{} (2.2$\times$ data) & 3.4B & \textbf{76.7} & \textbf{100.0} & \textbf{96.7} & \textbf{87.3} & \textbf{98.7} & 96.0 & \textbf{94.0} & \textbf{90.0} & 74.0 & 83.3 & 84.0 &
  82.0 & 80.0 & \textbf{53.3} & \textbf{85.3} & \textbf{94.0} & \textbf{86.0}$\pm$0.1 \\
  \midrule
  \multicolumn{19}{l}{\emph{(c) different backbone, native long-video context (5,600 memory tokens)}}\\
  SimpleMemVLA~\cite{simplememvla} & 5.7B & 78.0 & 100.0 & 96.0 & 92.0 & 100.0 & 100.0 & 90.0 & 94.0 & 90.0 & 64.0 & 86.0 & 90.0 & 94.0 & 46.0 & 94.0 & 98.0 & 88.2 \\
  \midrule
  \multicolumn{19}{l}{\emph{(d) privileged information / human}}\\
  GroundSG + oracle subgoals~\cite{robomme} & 3.4B & 85.8 & 100.0 & 100.0 & 49.7 & 98.8 & 95.0 & 99.2 & 80.2 & 83.3 & 97.3 & 100.0 & 100.0 & 87.8 & 15.6 & 97.0 & 55.6 & 84.1 \\
  Human~\cite{robomme} & -- & 96.0 & 100.0 & 80.0 & 78.0 & 90.0 & 92.0 & 92.0 & 90.0 & 92.0 & 92.0 & 98.0 & 90.0 & 90.0 & 98.0 & 84.0 & 86.0 & 90.5 \\
  \bottomrule
  \end{tabular}%
  }
  \vspace{-8pt}
  \caption{\textbf{RoboMME per-task success (\%)}, test split, 50 episodes per task, grouped into the benchmark's four memory suites; task abbreviations as in~\cite{robomme}. Data multipliers are relative to the benchmark demonstrations. \ours uses at most 512 memory tokens. SimpleMemVLA, listed separately, uses a different VLM backbone and feeds the full timestamped video history as context.}
  \label{tab:robomme_pertask}
  \vspace{-8pt}
\end{table*}

We structure our experiments to answer:
\begin{enumerate}
    \item Does \ours{} improve memory-dependent manipulation over a memory-less $\pi_{0.5}$, existing memory-augmented VLAs, and a human high-level policy, and how does it behave under distribution shift, generalization to real world tasks, and on tasks that need no memory?

    \item What are the individual and complementary contributions of perceptual and structured symbolic memory to long-horizon manipulation?

    \item How much does generated training data contribute?
    
    \item What inference overhead does the memory add?
\end{enumerate}
\subsection{Experimental Setup}
\label{subsec:exp_setup}

\paragraph{Datasets and Tasks.}We evaluate \ours{} on four simulated manipulation benchmarks, using $\pi_{0.5}$~\cite{pi_0.5} as the base policy throughout. We use RoboMME~\cite{robomme} as our primary testbed. It comprises 16 deliberately non-Markovian long-horizon tasks that cover temporal, spatial, object, and procedural memory with episodes extending beyond 1,000 steps. To test for generalization beyond training distribution, we also evaluate zero-shot on RoboMME-Plus~\cite{robommeplus} which retains the same tasks but introduces distribution shifts through more objects, continuous object motion, tighter timing, occluding barriers, and limited retries. LIBERO-Mem~\cite{libero_mem} adds object-centric partial observability, requiring policies to track object states and identities across interactions, recover spatial and relational information after occlusion, and reason over temporally ordered subgoals. Finally, the standard LIBERO suites~\cite{liu2023libero}, where tasks can largely be solved from the current observation~\cite{robomme}, test whether memory augmentation preserves performance on tasks that need no memory.

\paragraph{Real-Robot Experiments.} 
We evaluated \ours on the Franka Droid setup~\cite{droid}.The robot receives \(224 \times 224\) RGB images from a fixed right-side camera and a wrist-mounted camera, along with joint-space proprioception. Demonstrations were collected by teleoperation at \(15\,\mathrm{Hz}\), with actions specified as seven joint position targets and a continuous gripper width. The 3 tasks namely `Plant', `Pot Timer', and `Sponge' evaluated three different aspects of the embodied memory. \textbf{Sponge} tests the spatial recall by requiring the robot to place a sponge on a plate and then return it to its unmarked starting location.
\textbf{Plant} tests event counting by requiring the robot to add exactly two scoops of soil to a pot, set down the shovel, and plant a flower.
\textbf{Pot Timer} tests interval timing by requiring the robot to place a pot on a stove, wait approximately \(30\,\mathrm{s}\) while the scene remains nearly unchanged, and then add a pepper. See Appendix F for further details.

\paragraph{Implementation Details.}
All experiments use $\pi_{0.5}$~\cite{pi_0.5} as the base policy, with approximately 100M additional parameters for memory and auxiliary modules. RoboMME and real-robot models are initialized from the $\pi_{0.5}$ checkpoint, while LIBERO-Mem and LIBERO models start from OpenPI's LIBERO fine-tuned checkpoint~\cite{openpi2025}, following their respective baselines. We train with AdamW (peak learning rate $5{\times}10^{-5}$, batch size 64) on four A100 GPUs for 120k steps on RoboMME, 10k on LIBERO-Mem, and 5k on LIBERO. RoboMME training uses either the benchmark demonstrations alone (1$\times$ data) or adds generated episodes, which form 35\% of each training batch (2.2$\times$ episodes in total). We follow the official evaluation protocols and report mean success rates over three seeds. The real-robot model uses memory  similar to simulation and is trained on 50 teleoperated demonstrations per task. Further implementation and evaluation details are provided in Appendices A and E.

\begin{figure*}[t]
  \centering
  \includegraphics[width=\linewidth]{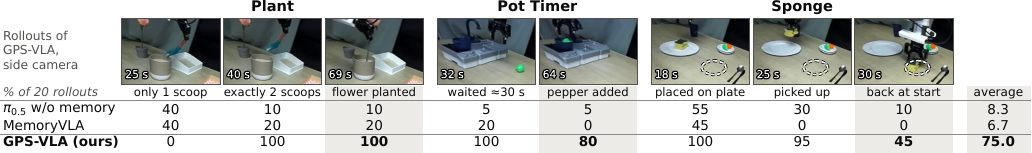}
  \vspace{-8pt}
  \caption{\textbf{Real-robot results.} Each column is one step of a task: a frame from a \ours rollout (elapsed time in the corner) above the percentage of 20 rollouts per method that reached it. Shaded: full-task success. Dashed ellipse: start location of the sponge.}
  \label{fig:real_robot}
  \vspace{-8pt}
\end{figure*}
\paragraph{Baselines.}
We compare against published results under each benchmark's protocol. They fall into four groups: the memory-less base policy $\pi_{0.5}$~\cite{pi_0.5}; memory-augmented VLAs with perceptual or latent memory~\cite{robomme,t2mem,memoryvla,nativemem,GMP,jiang2026memoryvam,libero_mem,simplememvla}; methods that add an external VLM for memory or planning~\cite{memer,ponderpounce,helm,2am}; and references with privileged information, namely oracle subgoals and a human high-level policy~\cite{robomme}.

\paragraph{Training Data.}
RoboMME's 1{,}600 demonstrations show only expert behavior, never the states a policy reaches after an error. We therefore add episodes generated with the benchmark's simulator and scripted solver: 1{,}737 solver demonstrations for tasks that need precise manipulation or long action sequences, and 251 takeover corrections, in which our policy acts until it stalls and the solver completes the task, as in HG-DAgger~\cite{Hg_dagger}. Only the solver's actions are supervised, while the failed attempt stays in the memory context. Scene seeds are disjoint from the test split, and we do not ablate the two sources separately. Appendix D details this data generation process.
\subsection{Main Results}
\label{subsec:main_results}

\paragraph{Memory-dependent tasks.}
On RoboMME (\cref{tab:robomme_pertask}), \ours achieves 77.7\% success when trained using only the benchmark demonstrations, compared with 17.9\% for memoryless $\pi_{0.5}$ and 60.8\% for PonderPounce, which uses a 3.7$\times$ larger model. The difference is particularly pronounced on the two swap tasks (VUS, BUS), where the cube remains hidden while its container is moved. On these tasks, \ours achieves 88.7\% and 88.0\%, respectively, whereas no competing method in the benchmark-only setting exceeds 38.0\%. The symbolic records preserve the association between the cube and its container across the swap (\cref{subsec:ablation}).

With additional generated data, \ours reaches 86.0\% average success, compared with 75.5\% for PonderPounce, which is trained with 9$\times$ the benchmark data. It also surpasses GroundSG with oracle subgoals (84.1\%) and approaches the human high-level policy (90.5\%). SimpleMemVLA achieves 88.2\%, using a larger backbone and an 11$\times$ larger memory-token and compute budget. InsertPeg remains challenging for \ours, with 53.3\% success; GroundSG with oracle subgoals also performs poorly on this task (15.6\%), suggesting that precise manipulation remains a challenge beyond memory. PonderPounce performs better on the Reference suite in the generated-data setting.

\begin{figure*}[t]
    \centering
    \includegraphics[width=\linewidth]{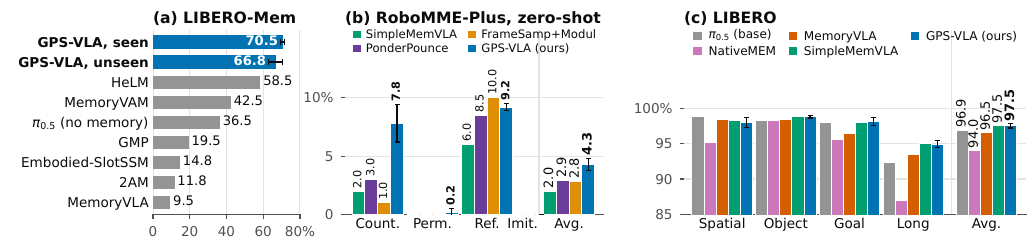}
    \caption{\textbf{Results on LIBERO-Mem~\cite{libero_mem}, RoboMME-Plus~\cite{robommeplus}, and LIBERO~\cite{liu2023libero}} (success rate, \%). \textbf{(a)} \textbf{LIBERO-Mem}, full task success over 10 tasks $\times$ 20 episodes~\cite{libero_mem,memoryvla,GMP,2am,jiang2026memoryvam,helm}. HeLM~\cite{helm} and $\pi_{0.5}$ use unseen initial states; the other baselines do not state the split, and Embodied-SlotSSM~\cite{libero_mem} reports subgoal coverage. \textbf{(b)} Zero-shot success on \textbf{RoboMME-Plus} by suite, 50 episodes per task~\cite{robommeplus,simplememvla,ponderpounce,robomme}; the same methods reach 44--88\% on RoboMME. \textbf{(c)} \textbf{LIBERO} suites for the $\pi_{0.5}$ base and memory-augmented methods~\cite{openpi2025,nativemem,memoryvla,simplememvla}. 
    }
    \vspace{-8pt}
    \label{fig:benchmarks}
\end{figure*}

On LIBERO-Mem (\cref{fig:benchmarks}a), \ours achieves 66.8\% success on unseen initial states, compared with 36.5\% for memoryless $\pi_{0.5}$ and 58.5\% for HeLM, which uses a 7B VLM planner. This provides a complementary evaluation on tasks requiring the retention of past object interactions and spatial relationships.

\begin{figure}[t]
    \centering
    \makebox[\linewidth][c]{%
        \includegraphics[width=\linewidth]{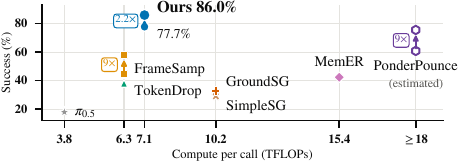}
    }
    \vspace{-8pt}
    \caption{\textbf{Compute against success on RoboMME dataset.}}
    \label{fig:compute_success}
    \vspace{-8pt}
\end{figure}
\paragraph{Generalization and memory-free tasks.}
Under the zero-shot distribution shifts of RoboMME-Plus, \ours degrades the least among all policies (\cref{fig:benchmarks}b). SimpleMemVLA, for example, decreases from 88.2\% on RoboMME to 2.0\% on RoboMME-Plus. \ours obtains the highest average success at 4.3\%, although the low absolute success rates indicate that the evaluated methods do not transfer reliably to these shifts. We hypothesize that two factors contribute, which we do not disentangle: the shift degrades the perception of the base model, and the additional objects and occluders cause the color-based recognizer to write incorrect records.

On the standard LIBERO suites, adding memory preserves the performance of the underlying policy (\cref{fig:benchmarks}c). So adding our dual perceptual and symbolic memory does not hurt Markovian tasks.

\paragraph{Real-robot results.}



\vspace{-5pt}
Our real-robot policy achieves 75.0\% full-task success across 60 rollouts,
compared with 8.3\% for the matched memory-free $\pi_{0.5}$ and 6.7\% for
MemoryVLA (\cref{fig:real_robot}).
\ours scoops exactly twice in all 20 Plant rollouts and waits approximately
30\,s in all 20 Pot Timer rollouts, yielding 100\% and 80\% full-task
success, respectively.
On Sponge, it retrieves the sponge from the plate in 19 of 20 rollouts,
but returns it to its original position in only 9 of 20. 
Failure cases in all the rollouts either relate to failure to grasp the object or placing the objects correctly at destination. 
On the real robot, median round-trip latency per inference call is 95\,ms for our policy and 76\,ms for the matched memory-free $\pi_{0.5}$, while MemoryVLA takes $\approx$279\,ms across tasks. All three policies use
asynchronous inference and maintain a 15\,Hz robot control rate by
executing buffered actions while the next chunk is computed. More details in Appendix F.

\vspace{-5pt}
\paragraph{Efficiency.} Memory only helps if it fits inside the control loop, so we ask what \ours pays for its gains. \cref{fig:compute_success} plots average success against compute per policy call. \ours needs 7.1 TFLOPs, against 3.8 for the memory-free $\pi_{0.5}$, and reaches up to 86.0\%; PonderPounce, the strongest baseline, requires much larger TFLOPs. Most of the overhead comes from encoding newly observed frames (2.9 TFLOPs) and reading memory adds just 0.4. On an A100, a policy call takes 220 ms, versus 77 ms for $\pi_{0.5}$.

\subsection{Ablation Study}
\label{subsec:ablation}
\cref{tab:ablations} shows that the two memories fail on different suites. Without the records, Permanence collapses, since frames show where an object was hidden but do not track it afterward; without the perceptual memory, Imitation does, since records do not store the demonstrated motion. Reference needs both. Removing the goal-cell loss decreases SR by 7.7\%, all in Reference and Permanence, where the records name one target among similar objects: the policy receives the records but does not act on them reliably. Removing the temporal recency clock costs 1.8 points, mostly in Imitation. Generated data increases SR by 8.3\%, mostly in Imitation.

\begin{table}[t]
  \centering
  \setlength{\tabcolsep}{4pt}
  \resizebox{\columnwidth}{!}{%
  \begin{tabular}{l|cccc|c}
  \toprule
   & Cnt. & Perm. & Ref. & Imit. & Avg \\
  \midrule
  \multicolumn{6}{l}{\emph{(a) benchmark demonstrations only}}\\
  \ours & \textbf{85.4} & \textbf{92.0} & \textbf{81.7} & 51.8 & \textbf{77.7}$\pm$0.3 \\
  \quad perceptual memory only & 61.8 & 31.2 & 37.5 & \textbf{69.8} & 50.1$\pm$0.5 \\
  \quad symbolic memory only & 74.2 & 75.2 & 49.5 & 32.2 & 57.8$\pm$0.6\\
  \midrule
  \multicolumn{6}{l}{\emph{(b) additional generated data (2.2$\times$)}}\\
  \ours & \textbf{90.2} & \textbf{94.7} & \textbf{80.8} & 78.2 & \textbf{86.0}$\pm$0.1 \\
  \quad without goal-cell loss & 89.0 & 82.7 & 62.3 & \textbf{79.2} & 78.3$\pm$0.6 \\
  \quad without temporal recency clock & 89.3 & 93.8 & 79.8 & 73.8 & 84.2$\pm$1.2 \\
  \bottomrule
  \end{tabular}}
  \caption{\textbf{Ablations} on RoboMME (success rate \% over three seeds). Rows within each block share the training data.}
  \label{tab:ablations}
  \vspace{-10pt}
\end{table}
  
\subsection{Failure Analysis}
\label{subsec:failure}
Retaining task history does not guarantee that it is interpreted or executed correctly. We analyze the failures of \ours in Appendix G and summarize the main findings here. Most failures (58\%) involve selecting the wrong object, target, or container, particularly when object identity must be maintained across scene changes. Errors can also originate during memory construction: after an object swap, the writer may associate a cube with the wrong container, leading the policy to act on an incorrect record. Test-time memory removal highlights the complementary roles of the two memory pathways (19.6\% success without symbolic records, 56.0\% without perceptual memory, and 8.3\% without either). However, access to both memories does not ensure that inconsistencies between symbolic records and visual history are detected. A further 27\% of failures occur during execution, concentrated on Peg insertion task, where precise insertion remains challenging even after the correct peg end is grasped. Finally, the rule-based writer assumes known object colors and task templates, and uniform frame sampling may miss brief events; a learned writer~\cite{haresh2026notestoself,mem} and event-aware retention are left to future work.

\section{Conclusion}
\label{sec:conclusion}

We presented \ours, a memory-augmented vision-language-action model for long-horizon manipulation that fuses perceptual and persistent symbolic memory. Perceptual memory retains visual and motion information from the episode, while symbolic memory stores task-relevant facts and object relationships that may no longer be visible. Goal-cell supervision grounds this symbolic memory in the spatial representations used for action. Experiments on RoboMME and LIBERO-Mem show that both memory streams are necessary for tasks requiring persistent information over a long interaction, because either memory alone is not sufficient. At the same time, the results shows important limitations: incorrect symbolic associations can propagate into action selection, fine-grained manipulation remains difficult even when relevant task information is present, and performance degrades substantially under visual distribution shift. The results therefore show that effective memory for manipulation is more than storing and retrieving past information. A VLA policy needs to verify remembered information against current observations and reliably translate it into physical actions. Working towards such capabilities is an important area for future work on memory-enabled VLAs and robotic.

\section*{Acknowledgments}
We gratefully acknowledge support from the hessian.AI Service Center (funded by the Federal Ministry of Research, Technology and Space, BMFTR, grant no.~16IS22091) and the hessian.AI Innovation Lab (funded by the Hessian Ministry for Digital Strategy and Innovation, grant no.~S-DIW04/0013/003).

\section{LLM Usage Statement}
During the preparation and writing of this work, we used Claude code to assist with data preprocessing setup and coding. The ideas came from internal discussions. However, the authors independently verified all assisted and generated code and data. We also used ChatGPT and Grammarly for writing correction, typos, and grammar fixes. The AI tools were not used for scientific hypothesis, motivation and research question, experiment design, or result interpretation. The authors maintain full accountability for the accuracy of the final work.

{
    \small
    \bibliographystyle{ieeenat_fullname}
    \bibliography{main}
}
\clearpage
\appendix
\providecommand{\AppTocSec}[2]{\noindent\hyperref[#1]{\textbf{\makebox[1.8em][l]{\ref*{#1}}#2}}\dotfill\pageref{#1}\par}
\providecommand{\AppTocSub}[2]{\noindent\hspace{1.8em}\hyperref[#1]{\makebox[2.4em][l]{\ref*{#1}}#2}\dotfill\pageref{#1}\par}
\providecommand{\AppTocPlain}[2]{\noindent\hyperref[#1]{\textbf{#2}}\dotfill\pageref{#1}\par}
\twocolumn[{%
  \centering
  {\Large\bfseries Appendix\par}
  \vspace{0.5em}
  \begin{minipage}{0.72\textwidth}
    \small
    {\normalsize\bfseries Contents\par}\vspace{3pt}\hrule\vspace{6pt}
    \AppTocSec{app:impl}{Training and Implementation Details}
    \AppTocSec{app:percep}{Perceptual Memory}
    \AppTocSec{app:symbolic}{Symbolic Memory}
    \AppTocSec{app:data}{Training Data Generation}
    \AppTocSec{app:eval}{Evaluation Protocols, Baselines, and Efficiency}
    \AppTocSec{app:real}{Real-Robot Experiments}
    \AppTocSub{app:real_setup}{Setup and Tasks}
    \AppTocSub{app:real_training}{Policy, Training, and Evaluation}
    \AppTocSub{app:real_results}{Additional Results}
    \AppTocSec{app:failure}{Failure Analysis}
    \AppTocSec{app:qualitative_results}{Qualitative Results}
    \AppTocSub{app:qual_sim}{Simulation Evaluation}
    \AppTocSec{app:limits}{Limitations and Broader Impact}
    
    \vspace{5pt}\hrule
  \end{minipage}
  \vspace{1.2em}
}]
\section{Training and Implementation Details}\label{app:impl}
\paragraph{Compute.}
We train each model on four NVIDIA A100 GPU for approx 27-29 hours, a total
of 100-120 GPU-hours per training run. \ours also has a lower reported training cost than SimpleMemVLA~\cite{simplememvla} (about 110 A100 GPU-hours versus 20\,h on 128 H100 GPUs) and lower per-call inference compute than PonderPounce~\cite{ponderpounce} (Fig.~\ref{fig:compute_success}).
\paragraph{Train and Eval Recipe.}
\ours start from a pre-trained $\pi_{0.5}$. Then we train the language backbone, the action expert, and all memory modules
jointly with the flow-matching loss, plus the goal-cell loss. The SigLIP vision tower and the perceptual compressor are frozen. We use AdamW ($\beta_1{=}0.9$, $\beta_2{=}0.95$, weight decay $10^{-10}$), gradient clipping at
norm 1.0, a linear warmup over the first 5\% of the schedule to a peak learning rate of $5{\times}10^{-5}$ and a cosine
decay to $10^{-6}$. The global batch is 64 on four A100 GPUs with sharded data parallelism. We evaluate the
exponential moving average of the weights (decay 0.999). \cref{tab:app_hparams} lists parameters across the benchmarks.

\begin{table}[h]
\centering
\small
\setlength{\tabcolsep}{3pt}
\resizebox{\columnwidth}{!}{%
\begin{tabular}{llll}
\toprule
 & RoboMME & LIBERO-Mem & LIBERO \\
\midrule
Training steps & 120k  & 10k & 5k \\
Proprioception tokens in prefix & yes & no & no \\
Goal-cell loss weight $\lambda$ & 0.1 & 0.1 & 0.1 \\
Generated data & 35\% of each batch & -- & -- \\
\bottomrule
\end{tabular}}
\caption{\textbf{Benchmark setup details.}}
\label{tab:app_hparams}
\end{table}

\paragraph{Training samples.}
We select training examples by sampling execution frames uniformly from all episodes, treating each frame as a separate sample. For RoboMME tasks that start with a video demonstration, those frames are added to memory but not used for supervision. For each sample, both memories are constructed using only the frames observed up to that point. The perceptual memory contains 128 frames sampled uniformly from this history, and the symbolic memory uses the most recent Writer snapshot available. Token ages are measured relative to the sampled frame. We run the Writer offline once for each training episode and use the same setup during online inference. We apply color augmentation but skip geometric augmentation, since changing geometry would disrupt the image-cell coordinates stored in the records and used as goal-cell targets.

\paragraph{Inference.}
At each policy call, we update the memories with frames observed since the last call; for RoboMME, this is 16 frames. The Writer's recognizers process every frame, including those from the preceding video demonstration. We then compute both memories once, use them for the policy call, and leave them unchanged while the policy executes the predicted action chunk.

\section{Perceptual Memory}
\label{app:percep}

\paragraph{Compressor.}
The compressor takes the $8{\times}8$ grid of 2048-dim patch features described in \cref{subsec:Perceptual_Mem}. After layer normalization and a learned projection to 512 dim, learned embeddings of the patch coordinates are added. During pretraining, the compressor has twelve learned queries, which cross-attend to the 64 patches using eight attention heads, and it is trained to reconstruct the input patches from either the first four queries or all twelve. The policy uses only the first four; these are the queries $\mathbf{Q}\in\mathbb{R}^{4\times512}$ of \cref{subsec:Perceptual_Mem}. Four queries per frame keep the memory at $128{\times}4=512$ tokens, the budget of RoboMME~\cite{robomme}; all twelve would triple the memory cost for finer spatial detail. The compressor encoder has 5.53M parameters. The decoder, used only during pretraining, has 4.24M parameters and consists of 64 learned queries with coordinate embeddings and a single cross-attention block.

For RoboMME, we pretrain the compressor for 5{,}000 updates on 19k frames sampled from the training episodes and use another 1k training frames for validation; no test frames are used. We use the reconstruction loss described in~\cref{subsec:Perceptual_Mem}. After pretraining, we remove the decoder, freeze the compressor, and compute and cache the compressed features of all training frames.

On LIBERO and LIBERO-Mem, the perceptual memory provides limited frame-specific visual information beyond temporal encoding.

\paragraph{Uniform episode-level retention.}
At timestep $t$, we select up to 128 frames evenly spaced across the
available episode history. For $t\geq127$, the selected frame indices
are
\begin{equation}
\mathcal{S}_t =
\left\{
\left\lfloor \frac{jt}{127} \right\rfloor
: j=0,\ldots,127
\right\},
\end{equation}
where $t$ is the index of the current frame and $j$ indexes the
128 sampling positions. The floor operation maps each sampling
position to an integer frame index. This construction includes both
the first frame ($i=0$) and the current frame ($i=t$), with the
stride increasing with the length of the episode. For $t<127$, we retain all
$t+1$ available frames and mask the remaining slots. The selected
indices are recomputed from the full frame archive at each policy call.

\paragraph{Dual-clock temporal encoding.}
Each memory token carries a 768-dim position information comprising 256 temporal and 512 spatial channels. For a retained frame $i$ at timestep $t$, we encode its absolute frame index and its logarithmic age,
$\tau_{i,t}=\log(1+t-i)$, using separate sinusoidal encodings. The absolute component retains 64 frequencies sampled uniformly from the original 128-frequency encoding, while the age component uses 64 frequencies spanning $1$ to $1/8$:
\begin{equation}
\begin{aligned}
\boldsymbol{\phi}_{\mathrm{abs}}(i)
&=
\big[\sin(i\omega_n),\cos(i\omega_n)\big]_{n\in K},\\
\boldsymbol{\phi}_{\mathrm{age}}(i,t)
&=
\big[\sin(\tau_{i,t}\nu_m),\cos(\tau_{i,t}\nu_m)\big]_{m=0}^{63},
\end{aligned}
\label{eq:app_clock}
\end{equation}
where $\omega_n=10^{-4n/127}$ for $n=0,\ldots,127$,
$K=\{\lfloor 127j/63\rfloor:j=0,\ldots,63\}$, and
$\nu_m=8^{-m/63}$. The position code associated with the $k$-th compressed token of frame $i$ is
\[
\big[
\boldsymbol{\phi}_{\mathrm{abs}}(i);
\boldsymbol{\phi}_{\mathrm{age}}(i,t);
\mathbf{s}_{ik}
\big],
\]
where $\mathbf{s}_{ik}$ is the spatial encoding defined in \cref{subsec:Perceptual_Mem}. The age encoding provides finer temporal resolution for recent observations and coarse resolution for older ones. We compute age when reading the memory, so cached visual features receive the same positional encoding during offline training and streaming inference. The frequency range is chosen to cover the log-age values encountered in our episodes, which remain below 7.2 for episodes of up to 1{,}300 steps.

\paragraph{Instruction-conditioned action modulation.}
We concatenate each compressed visual token with its position code and map the resulting representation to the action expert, with a width of 1024, via a 7.4M-parameter memory encoder. Additionally, we condition the memory tokens on the instruction. Let $\mathbf{x}_s$ denote a memory token and $\mathbf{y}_l$ an instruction token. We stop gradients through the instruction tokens and compute their matching scores with each memory token as:
\begin{equation}
\begin{aligned}
c_{sl}
&=
\beta
\left\langle
\widehat{\mathbf{W}}_m\mathbf{x}_s,
\widehat{\mathbf{W}}_i\mathbf{y}_l
\right\rangle,\\
\bar{\mathbf{y}}_s
&=
\sum_l
\operatorname{softmax}_l(c_{sl})
\operatorname{SiLU}(\mathbf{W}_v\mathbf{y}_l),\\
\mathbf{x}_s
&\leftarrow
\mathbf{x}_s+
\sigma\!\left(\max_l c_{sl}\right)
\mathbf{W}_r
\operatorname{SiLU}
\left(\mathbf{x}_s\odot\bar{\mathbf{y}}_s\right),
\end{aligned}
\label{eq:app_gate}
\end{equation}
where $\widehat{\mathbf{W}}_m$ and $\widehat{\mathbf{W}}_i$ project to 256 dimensions followed by $\ell_2$ normalization, $\beta=4$, and $\sigma$ denotes the sigmoid function. The projection $\mathbf{W}_r$ is initialized near zero, with standard deviation 0.002. The maximum matching score determines the gate strength, allowing the instruction to modulate each memory token while retaining its original representation.

The resulting 512 memory tokens modulate all 18 layers of the action expert through FiLM conditioning:
\begin{equation}
\begin{aligned}
\mathbf{m}_l &= \operatorname{Attn}(\mathbf{h}_l,\mathbf{M}), \qquad
[\boldsymbol{\gamma}_l;\boldsymbol{\beta}_l] = \mathbf{W}_l\mathbf{m}_l, \\
\mathbf{h}'_l &= (1+\boldsymbol{\gamma}_l)
\odot \operatorname{RMSNorm}(\mathbf{h}_l)
+\boldsymbol{\beta}_l .
\end{aligned}
\label{eq:app_modulation}
\end{equation}
At each layer, the action tokens attend to the memory using grouped-query attention with four query heads and one shared key/value head, each having width 256. The attended features are projected to the FiLM scale and shift parameters and applied to the RMS-normalized hidden states.

\section{Symbolic Memory}
\label{app:symbolic}

\ours symbolic memory represents task-relevant history as a set of
typed records. Each record is embedded as a sum of per-field
embeddings, similar to entity encoders for structured game
observations and per-feature embeddings for tabular
data~\citeApp{vinyals2019alphastar,gorishniy2021revisiting}. The reader
treats records as an unordered set~\citeApp{zaheer2017deepsets,lee2019set},
and randomly permuting entity IDs during training approximates
invariance to identifier assignment, as in relational
pooling. Complementary robot memories
store history as textual world states, scene graphs, or retrieved
keyframes with language
subgoals~\cite{Statler,memer,gu2024conceptgraphs};
these are usually consumed by a planner or a high-level model,
whereas our records condition the low-level policy directly.
Similar to ECoMEM~\citeApp{ecomem} we also passes
field-based records through a set-based reader with per-sample
entity-ID permutation similar to our work. We differ
in how records are written. ECoMEM grounds entities with pretrained
open-vocabulary detection and tracking and decays evidence over
time. Our writer instead uses color-based tracking and
proprioceptive event recognition, accumulates evidence
without temporal decay, and tracks execution progress with
task-specific goal templates. The policy uses symbolic records
alongside perceptual memory (\cref{subsec:Perceptual_Mem}). During
training, locations stored in frontier goal records provide spatial
supervision for the action expert (\cref{subsec:goal_cell_loss}).

\paragraph{Record format.}
The memory holds up to $R=64$ records over 31 episode-local entities
and uses a vocabulary of 54 predicate symbols. Records associate
predicates with entity identifiers and also encode truth,
confirmation, confidence, and age. The four record types are goals, object states and relations,
scene beliefs, and events. Scene beliefs store the last observed
location of an entity. Where a predicate has both an establishment
and a clearing event, these events encode opposite transitions of
the same state. This follows STRIPS-like state descriptions and the
initiation and termination of fluents in the event
calculus~\citeApp{fikes1971strips,kowalski1986logic}. 
\begin{table}[t]
\centering
\small
\caption{Symbolic-memory fields.}
\label{tab:app_record}
\begin{tabular}{p{0.22\linewidth}p{0.70\linewidth}}
\toprule
Field & Content in our implementation \\
\midrule
Type & Goal, object state or relation, scene belief, or event \\
Predicate & Role, state, event, or attribute symbol \\
Subject, object & Episode-local entity identifiers \\
Truth & True, false, or not known \\
Confirmation & Conditional or confirmed \\
Confidence & Quantized confidence\\
Age & Encoded in 16 discrete levels: Like the age clock of the perceptual memory, this resolves recent records finely and old ones coarsely. \\
Status flag & Satisfied, frontier, blocked, and excluded \\
Row, column & front view of Cell \\
\bottomrule
\end{tabular}
\end{table}

\paragraph{Recognition and tracking.}
The recognizer processes each frame
without a pretrained perception model. It detects interaction
events from gripper opening and end-effector pose
(\cref{tab:app_events}). Keyframe heuristics in manipulation have used gripper-state
transitions and low-velocity or pause conditions to identify
task-relevant poses~\citeApp{james2022coarse,shridhar2023perceiver}. For
tool-tracing tasks, we split the planar end-effector trajectory at
pauses, discard segments shorter than $3$\,cm, and label the
remaining segments by one of eight directions or by their direction
of rotation.

Fixed RGB thresholds identify candidate cubes, target rings,
containers, and highlight markers. We extract connected components
and filter them by area and aspect ratio. We associate detections across frames by optimal assignment~\citeApp{kuhn1955hungarian},
using a distance gate of 16--20 pixels and an area-ratio gate of
$[0.55,1.7]$. The area gate helps reject assignments to blobs formed
when objects touch. When an object track has no associated detection,
we extrapolate its position using the last estimated velocity for up
to six frames, after which we hold the predicted position fixed.
Target-region tracks are held at their last estimated positions
without extrapolation.

We localize interactions by projecting the end-effector position into
the front-view image using the calibrated camera. When a cube's track
is lost within 22 pixels of a stationary container, we infer an
\texttt{inside} relation and maintain its association with that
container even if the container subsequently moves. We classify a
cube as \texttt{highlighted} when more than 35\% of the pixels in an
annulus around it are white. Entry into a target region is detected
when, while the arm is elsewhere, more than half of the pixels in
the region's center differ from their values in the initial scene.
We assign confidence scores of $1.0$ to proprioceptive events and
$0.9$ to image-based detections. 
\begin{table}[t]
\centering
\small
\caption{Proprioceptive event rules. $w$ is gripper
opening and $z$ is end-effector height.}
\label{tab:app_events}
\begin{tabular}{lp{0.73\linewidth}}
\toprule
Event & Evidence \\
\midrule
Grasp & $4\,\text{mm}<w\leq3\,\text{cm}$, with opening stable
within $1.5$\,mm over three frames \\
Pick & After a grasp, $z$ rises $3$\,cm above the grasp height \\
Release & After a pick, $w>3$\,cm \\
Press & The closed, empty gripper ($w\leq4$\,mm) descends from
$z>6$\,cm to $z<3.5$\,cm and then rises \\
Push & The closed, empty gripper travels more than $6$\,cm
horizontally at $z<3.5$\,cm \\
Arrival & The arm pauses after traveling more than $5$\,cm while
carrying an object \\
\bottomrule
\end{tabular}
\end{table}

\paragraph{Object identifiers.}
Track association links detections across frames, while entity
association determines which identifier is assigned to each
detection in memory. We assign a detection to the nearest existing
entity of the same type and color within 28 pixels, using a tighter
threshold of 14 pixels for target regions. If no such entity is
found, we assign the next available identifier from
$1,\ldots,31$. Detections in the initial scene are assigned jointly
to avoid merging neighboring objects, which can occur with greedy
matching. When an entity is no longer detected, its scene belief
retains its last observed location. This location is kept separate
from the extrapolated position used for track association.

\paragraph{Belief update.}
Each object state or relation maintains a bounded evidence score
$L$, updated using clamped log-odds in a manner similar to
probabilistic occupancy mapping~\citeApp{hornung2013octomap}. For an
observation with confidence $c_t$, we use $s_t=+1$ to indicate
support for the state or relation and $s_t=-1$ to indicate
contradictory evidence. The update is
\begin{equation}
L_t=\operatorname{clip}(L_{t-1}+2c_ts_t,-B,B),
\qquad B=4,\quad L_0=0,
\label{eq:app_logodds}
\end{equation}
where \(B\) is the maximum magnitude (clipping bound) of the evidence score \(L_t\).
A record is confirmed true when $L_t\geq1.5$ and remains confirmed
as long as $L_t\geq0.75$. The corresponding thresholds for confirmed
false are symmetric. Records that meet neither the confirmation nor
the retention threshold remain tentative. Given the confidence
values used by the recognizer, a single supporting observation is
sufficient to confirm a record starting from $L_0=0$. Missing
detections do not count as contradictory evidence, and the score
does not decay over time. Containment relations are mutually
exclusive: when a cube is assigned to a new container, its previous
containment relation is set to $-B$ and marked as excluded.
\paragraph{Goals and progress.}
Rules identify a task template from the instruction and
extract its arguments, such as colors, counts, ordinals, and
before/after relations. The writer retains only recognizer outputs
relevant to the selected template. For sequential templates, a
pointer $n$ tracks the current step: goals with $k<n$ are marked as
satisfied, the goal with $k=n$ is on the frontier, and all
subsequent goals are blocked. The pointer advances only when the
writer observes an execution event of the type that completes the
frontier goal. This provides an event-driven finite-state monitor,
similar to a reward machine~\citeApp{icarte2018using}, but is used to
track task progress rather than assign rewards.

Repetitions of a fixed sequence are unrolled into consecutive steps
of the template. When the instruction instead asks for a number of
interchangeable completions, such as a given number of cubes per
color, all unmet instances are placed on the frontier, while the
subsequent step remains blocked until the requested count is
reached. Each distinct completion is recorded only once.
Events recognized in a demonstration are used to bind template
arguments, including the object, destination, manner, and order,
but do not count as execution completions. For spatial grounding,
an acquisition or press goal points to the object, whereas a
placement, insertion, or movement goal points to its destination.
When the acquisition target is hidden, a confirmed \texttt{inside}
relation allows the goal to point to the corresponding container.
If a goal's target has not been localized, no spatial coordinate is
assigned.

\paragraph{Serialization and causal alignment.}
The writer serializes records in a fixed order: goals, object states
and relations, events, and scene beliefs. When the 64-record limit
is reached, the oldest events are dropped first to preserve recency. During training, we
run the writer offline and cache the memory whenever it changes.
At frame $t$, the dataset retrieves the latest cached memory
available at or before $t$ and recomputes record ages relative to
$t$. The demonstration is provided as task context, while
execution records are generated using only the observation prefix
up to frame $t$. At deployment, the same deterministic recognizer
and writer are used, ensuring that training and deployment produce
the same records given the same demonstration and observation
prefix.

\paragraph{Reader.}
For record $r$, let $x_{r,f}$ be the value of field $f$ and
$\mathbf{E}_f$ its 256-dimensional embedding table. The reader
computes
\begin{equation}
\begin{aligned}
\mathbf{e}_r &= \operatorname{LN}\Bigl(\textstyle\sum_{f=1}^{11}\mathbf{E}_f[x_{r,f}]\Bigr),\\
\mathbf{m}_r &= \sqrt{2048}\,\mathbf{W}_{\mathrm{out}}\,
\operatorname{LN}\bigl(g(\mathbf{e}_1,\ldots,\mathbf{e}_R)_r\bigr).
\end{aligned}
\label{eq:app_reader}
\end{equation}
Here $g$ consists of two pre-normalized Transformer blocks with
four attention heads and feed-forward width 1024, and
$\mathbf{W}_{\mathrm{out}}\in\mathbb{R}^{2048\times256}$. The
reader outputs one token per record. Without record-position
embeddings, permuting the input records permutes the outputs in
the same manner. During training, a separate per-sample permutation of
entity IDs is applied consistently to the subject and
object fields, preserving identity links while preventing reliance
on a fixed numbering. The 2.2M reader parameters are trained jointly
with the policy. Symbolic tokens are appended after the language
tokens and attend bidirectionally with image and language tokens.
Perceptual memory enters only to the action expert.

\paragraph{Goal-cell targets.}
For \cref{eq:goalcell}, we map the center of a frontier goal cell
$(r,c)\in\{1,\ldots,32\}^2$ to continuous coordinates on the
zero-indexed $16\times16$ patch grid:
\begin{equation}
\begin{aligned}
u &= \operatorname{clip}\Bigl(\tfrac{r-1/2}{2}-\tfrac12,\;0,\;15\Bigr),\\
v &= \operatorname{clip}\Bigl(\tfrac{c-1/2}{2}-\tfrac12,\;0,\;15\Bigr).
\end{aligned}
\end{equation}
For patch indices $i,j\in\{0,\ldots,15\}$, the target weight is
\begin{equation}
y_{ij}=\max(0,1-|u-i|)\,\max(0,1-|v-j|).
\end{equation}
We average the distributions of frontier goals with valid
locations and omit the auxiliary loss if none has a valid
location. A linear head maps the first action token's
1024-dimensional action-expert representation to 256 logits.
The target is computed from the records supplied to the policy,
not from simulator state.

\section{Training Data Generation}\label{app:data}

\paragraph{Sources.} Extra data were generated only for the more memory-intensive tasks as in RoboMME; for other benchmarks such as LIBERO-Mem, LIBERO, and RoboMME-plus, and real-world, no extra data were generated. Reported results were based on their predefined train/test split. Solver demonstrations are collected using the benchmark simulator and scripted solver on new scene seeds, in accordance with the recording format of the benchmark, including video demonstrations where available. In policy-takeover episodes, our policy acts in the scene until it stalls, runs out of steps, or encounters a recoverable failure, in line with the HG-DAgger paradigm~\cite{Hg_dagger}. A stall is defined as 12 consecutive action chunks without progress on the solver's current subgoal. The solver then takes over from the current environment state and completes the task. Only the solver's actions are supervised, while the policy's execution remains part of the episode and contributes to the memory context of subsequent supervised frames. We apply the same Writer pipeline to all generated episodes as to the original benchmark demonstrations. The scene seeds of all generated episodes are disjoint from the test split.

\paragraph{Additional training data.}
The two sources provide complementary training experiences: solver demonstrations provide complete task executions across new scene configurations, and policy-takeover episodes capture both policy-generated execution histories and solver continuations. Together, they broaden the range of trajectories represented in the training data. The additional data cover two suites: Imitation (InsertPeg, PatternLock, RouteStick) and Counting (BinFill, StopCube).

\paragraph{Effect of Additional Data.}
With the same model and training schedule, the additional data increase overall success from 77.7\% to 86.0\% (\cref{tab:robomme_pertask}). Most of the improvement occurs in the Imitation suite, increasing from 51.8\% to 78.2\%. RouteStick improves from 50.0\% to 94.0\%, InsertPeg from 14.0\% to 53.3\%, and PatternLock from 60.0\% to 85.3\%. Tasks without additional generated data change by no more than 5.3 percentage points.

\section{Evaluation Protocols, Baselines, and Efficiency}\label{app:eval}

\paragraph{RoboMME.}
We conducted our evaluation using the official test split, which involves 50 episodes per task and 800 episodes per run. We use policy seeds 7, 17 and 27, and report the mean and sample standard deviation across the seeds. Step budgets follow the benchmark. Checkpoints are evaluated every 10,000 steps, but success rates would improve if they were evaluated every 500 steps. However, we also evaluated checkpoints near the best step checkpoint to ensure it was not a coincidence. In this way, we evaluated nine checkpoints (three checkpoints with three random seeds each).
Baseline numbers are the published values on the leaderboard for the Dataset (RoboMME and RoboMME Plus). The FrameSamp+Modul with 9x data is only reported as an average in~\cite{ponderpounce}.

\paragraph{RoboMME-Plus.}
We evaluated the reported RoboMME checkpoint without modification, using three random seeds and 50 episodes per task. The model succeeded in 103 of
2,400 episodes (4.3\% overall): 7.8\% on Counting, 0.2\% on Permanence, 9.2\% on Reference, and 0.0\% on Imitation. This constitutes a zero-shot evaluation, with no adaptation or training on RoboMME-Plus, as defined by the leaderboard. This experiment assesses the VLA's ability to perform in out-of-distribution scenarios, where both the task and visual scene layout differ substantially from the training data distribution for the same high-level task description. Notably, in this evaluation, the model outperforms SimpleMemVLA~\cite{simplememvla}, which utilizes a video-based backbone with a 5,600-token budget compared to the 512-token budget and a nearly 1.7 times larger model backbone size used here.

\paragraph{LIBERO-Mem.}
This memory-focused dataset has 10 tasks. Each of the ten tasks is executed 20 times per split. The seen split uses the first 20 initial states from the training demonstrations; the unseen split uses held-out initial states, which we report. We train one model, select the checkpoint on the seen split, and evaluate it with three seeds. \cref{tab:app_liberomem} gives the per-task results. 

\begin{table}[h]
\centering
\small
\setlength{\tabcolsep}{2.4pt}
\resizebox{\columnwidth}{!}{%
\begin{tabular}{l|cccccccccc|c}
\toprule
Split & T1 & T2 & T3 & T4 & T5 & T6 & T7 & T8 & T9 & T10 & Avg \\
\midrule
Seen & 98.3 & 55.0 & 98.3 & 56.7 & 96.7 & 95.0 & 6.7 & 5.0 & 96.7 & 96.7 & 70.5 \\
Unseen & 81.7 & 55.0 & 90.0 & 60.0 & 95.0 & 91.7 & 3.3 & 0.0 & 98.3 & 93.3 & 66.8 \\
\bottomrule
\end{tabular}}
\caption{\textbf{LIBERO-Mem per task} (full success \%, three seeds, 60 rollouts per task and split). T1--T2: return a bowl or
bottle; T3--T6: repeat a pick-and-place 3, 3, 5 or 7 times; T7: swap two bowls; T8: rotate three bowls; T9--T10: cheese and
basket.}
\label{tab:app_liberomem}
\end{table}

The swap and rotate tasks (T7, T8) remain unsolved. Both require placing objects where other objects stood before, which the proprioceptive writer cannot represent: it records where releases happened, not which object was moved.

\paragraph{LIBERO.}
The openpi protocol is followed: a single model is used for all four suites, with 50 trials per task, ten settling steps, and step budgets of 220, 280, 300 and 520 for Spatial, Object, Goal and Long. We execute the full ten-action chunk per query, where openpi executes five and SimpleMemVLA executes eight. As in RoboMME, we also used 3 seed evaluations of the checkpoint to compute the average success rate.

\begin{figure}[t]
  \centering
  \includegraphics[width=\linewidth]{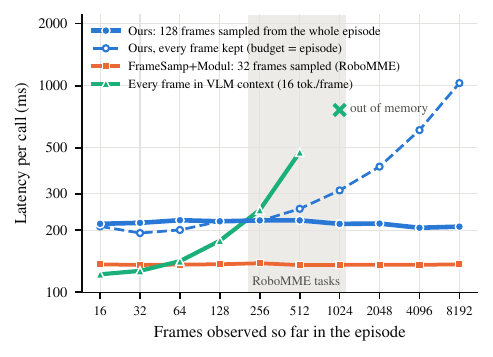}
  \caption{\textbf{Latency per policy call against the frames observed so far} (A100-40GB, bf16, batch 1). Shaded: the range
  of RoboMME episode lengths.}
  \label{fig:app_latency}
\end{figure}

\paragraph{Efficiency.}
A single policy call is measured on an A100-40GB in bfloat16 with batch size 1; each call adds 16 new frames to the memories and predicts one chunk. Each call requires 220\,ms, compared to 77\,ms for $\pi_{0.5}$. Approximately 90\,ms is spent updating the memories, primarily the compressor, which operates on the CPU in this implementation; approximately 120\,ms is allocated to the forward pass. Peak GPU memory is 8.3\,GB compared to 6.8\,GB. Floating-point operations are counted using XLA's cost analysis, with the flow-matching loop and the layer scans unrolled. Each call requires 7.14 TFLOPs: 3.53 for SigLIP on the 16 new frames and 3.60 for the policy, of which 0.41 is attributed to the memory. $\pi_{0.5}$ requires 3.19 by the same count; the 3.8 in \cref{subsec:main_results} is RoboMME's own count (3.75). \cref{fig:compute_success} presents the published counts of the other methods alongside the count from this work. Because the memory has a fixed budget, latency remains at 0.21--0.22\,s for all episode lengths (\cref{fig:app_latency}). FrameSamp+Modul, executed with RoboMME's code at its 32-frame setting, is faster (0.14\,s) but achieves 44.5\% on the benchmark data compared to 77.7\%. Feeding every frame to the VLM instead results in memory usage exceeding 40\,GB at 1{,}024 frames.

\section{Real-Robot Experiments}\label{app:real}

\subsection{Setup and Tasks}\label{app:real_setup}

We use a 7-DoF Franka arm with a parallel-jaw gripper in the DROID configuration~\cite{droid}. The policy receives images from a fixed side camera and a wrist-mounted camera, both at $224{\times}224$, together with the seven joint positions and gripper width. It outputs seven joint-position targets and a gripper command at 15\,Hz. We collect 50 teleoperated demonstrations per task at the same rate, giving 150 episodes in total and approximately two hours of data. Episodes last about 30--40\,s for Sponge and about one minute for each of the other tasks. We keep the frame rate and side-camera pose fixed between data collection and deployment, since the memories represent time in frames and locations in image coordinates. The robot also starts from the same arm pose in both settings. Each task uses a single fixed instruction.

\begin{figure*}[t]
  \centering
  \includegraphics[width=\textwidth]{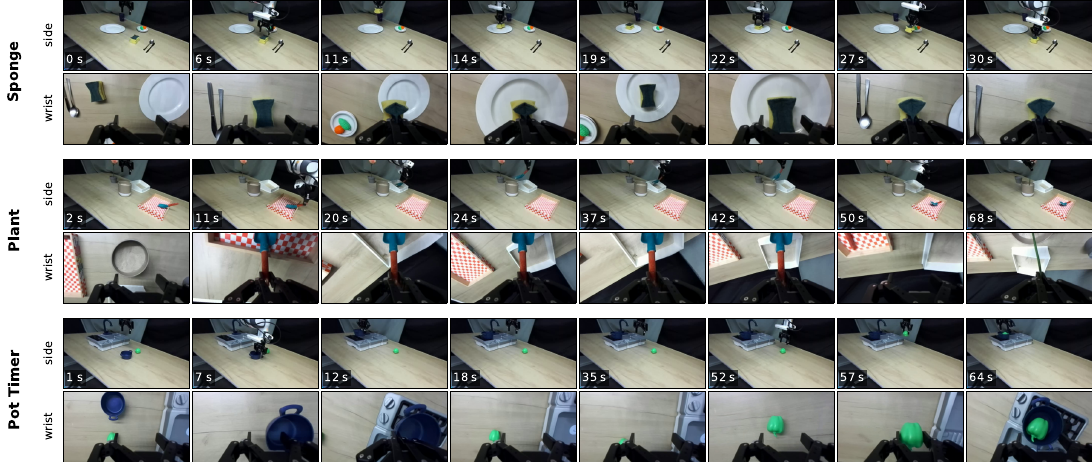}
  \caption{\textbf{Real-robot rollouts of \ours}. For each task, the top row shows the side-camera view, cropped to the workspace, and the bottom row shows the wrist-camera view. Elapsed time is indicated in the side-camera views. \textbf{Sponge}: the sponge is moved to the plate and returned to its initial location. \textbf{Plant}: two scoops of soil are transferred to the pot, the shovel is put down, and the flower is planted. \textbf{Pot Timer}: the pot is placed on the stove, the arm remains still for about half a minute, and the pepper is added.}
  \label{fig:app_qual_real}
\end{figure*}

Each task has one decision point at which the current images and joint positions are the same for two different correct actions, so the policy has to rely on memory (\cref{fig:app_qual_real}):
\begin{itemize}
    \item \textbf{Sponge} (spatial recall): The robot places a sponge on a plate, retracts, and then returns it to its initial location. This location is unmarked and varies across episodes.
    \item \textbf{Plant} (event counting): The robot transfers exactly two scoops of soil from a tray into a pot, puts the shovel down, and plants a flower. The scene changes very little between the two scoops.
    \item \textbf{Pot Timer} (interval timing): The robot places a pot on a stove, waits about 30\,s without moving, and then adds a pepper (green color). Neither the images nor the proprioceptive state changes during the wait.
\end{itemize}
A memory-free policy can only guess at these points (\cref{fig:real_robot}). Unlike in the simulated benchmarks, the demonstrations come from human teleoperation, and the memory runs inside the 15\,Hz control loop. The number of scoops and the waiting time are fixed per task, so the tasks test whether the policy tracks its own progress, not whether it follows a count given in the instruction.

\subsection{Policy, Training, and Evaluation}\label{app:real_training}

\paragraph{Policy and training.}
The real-robot policy uses the same architecture as the simulation model, including both memories, the same token budgets and reader (\cref{app:percep,app:symbolic}), and the training recipe described in \cref{app:impl}. We initialize it from the pretrained $\pi_{0.5}$ checkpoint. Two components are adapted to the real-robot setting. The perceptual-memory compressor is retrained on the demonstration frames. We replace the simulation recognizers in the Writer. The replacement recognizers detect interaction events (pick, place, and scoop) from gripper commands and hand motion, following rules similar to those in \cref{tab:app_events}. Object locations are obtained through color segmentation in the side-camera image. We use the same recognizers to process the demonstrations and during deployment. We train a single multi-task policy on all 150 demonstrations, without generated data. Joint-position targets are predicted as offsets from the current joint positions.

The two memories provide different information for these tasks. At 15\,Hz, the approximately 30\,s wait in Pot Timer falls within a single symbolic-memory age bucket, which covers roughly 17--34\,s. The resulting age representation cannot distinguish elapsed times within this interval, so the continuous clock in the perceptual memory (\cref{eq:app_clock}) provides the timing signal. By contrast, the scoop count and the sponge's initial location are explicitly represented in the symbolic records.

\paragraph{Evaluation.}
Both memories are updated at every observed frame, and the policy predicts chunks of 20 actions. In the main evaluation, we use asynchronous inference: the robot executes buffered actions while the next chunk is being computed. We also evaluate synchronous inference for comparison (\cref{tab:app_real_modes}). Each method is evaluated over 20 rollouts per task, using the stages shown in \cref{fig:real_robot} to assess progress; reaching the final stage counts as full success. The memory-free baseline is $\pi_{0.5}$, fine-tuned on the same demonstrations using the same training recipe but with both memories disabled. We evaluate MemoryVLA~\cite{memoryvla} under the same protocol.

\subsection{Additional Results}\label{app:real_results}

\paragraph{Failure cases.}
The remaining failures arise primarily from manipulation errors and imprecise placement. The memory correctly tracks the scoop count and elapsed wait in all 40 Plant and Pot Timer rollouts. In particular, the four Pot Timer rollouts that do not reach full success complete the wait correctly but fail during the subsequent pepper grasp or placement into the pot. On Sponge, the policy places the sponge on the plate and retrieves it in 19 of 20 rollouts, but returns it to its initial location accurately in only 9. The final placements instead cluster in a common area of the table. The policy therefore executes the task sequence reliably, but its recall of the initial position remains imprecise when that location varies widely across demonstrations.

\paragraph{Inference mode and multi-task training.}
\cref{tab:app_real_modes} compares asynchronous and synchronous inference, as well as multi-task and single-task training. The memory improves full-task success in both inference modes: from 7 to 27 successes with synchronous inference and from 5 to 45 with asynchronous inference, out of 60 rollouts. With synchronous inference, the multi-task policy also outperforms the single-task policies (27 versus 10 successes). Most of this difference comes from Plant and Pot Timer, while Sponge has six successes in both settings. Switching from synchronous to asynchronous inference further increases the success count of the multi-task policy with memory from 27 to 45. The memory-free baseline shows no corresponding improvement, with 5 successes under asynchronous inference compared with 7 under synchronous inference. We hypothesize that this difference is related to the pauses introduced by synchronous execution, where the robot waits for each new action chunk. These pauses change the temporal relationship between observations and executed actions compared with the continuous 15\,Hz demonstrations, potentially affecting the memories' frame-based timing.

\begin{table}[t]
\centering
\small
\setlength{\tabcolsep}{3.5pt}
\resizebox{\columnwidth}{!}{%
\begin{tabular}{lll|ccc|c}
\toprule
Inference & Training & Memory & Sponge & Plant & Pot Timer & Total \\
\midrule
Async & Multi-task & yes & \textbf{9} & \textbf{20} & \textbf{16} & \textbf{45} \\
Async & Multi-task & no & 2 & 2 & 1 & 5 \\
\midrule
Sync & Multi-task & yes & 6 & 12 & 9 & 27 \\
Sync & Multi-task & no & 1 & 6 & 0 & 7 \\
Sync & Single-task & yes & 6 & 2 & 2 & 10 \\
\bottomrule
\end{tabular}}
\caption{\textbf{Inference mode and multi-task training on the real robot}: full-task successes out of 20 rollouts per task (60 in total). The first two rows show \ours and the memory-free $\pi_{0.5}$ baseline from \cref{fig:real_robot}.}
\label{tab:app_real_modes}
\end{table}

\section{Failure Analysis}\label{app:failure}

\begin{figure}[t]
  \centering
  \includegraphics[width=\linewidth]{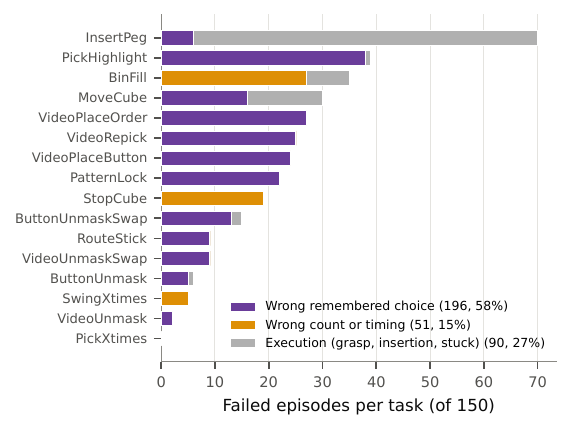}
  \caption{\textbf{Failed RoboMME episodes per task by cause} (\ours with three seeds evaluation, $50\times3=150$ episodes per task).}
  \label{fig:app_failures}
\end{figure}

\paragraph{Causes of Failure.}
\cref{fig:app_failures} presents a classification of 337 failed episodes of the reported model across three seeds, based on the benchmark's outcome. A failure is recorded when the policy selects an incorrect object, presses an incorrect button, makes an incorrect move, or miscounts; alternatively, the time budget may expire. Incorrect remembered choices account for 58\% of failures, predominantly in PickHighlight and video reference tasks. Incorrect counting or timing contributes to 15\% of failures (BinFill, StopCube). Execution errors constitute 27\%, primarily in InsertPeg, where 64 out of 70 failures result from time expiration without an incorrect choice. 

\paragraph{Test-time memory removal.}
The removal of memory at test time, without retraining, reveals the information accessed by the trained model (\cref{tab:app_subst}). When records are omitted, the success rate decreases to 19.6\%, and to 3.0\% for Counting. If only the visual content of the perceptual memory is removed, while retaining its slots and time stamps, performance drops to 56.0\%, with the majority of errors occurring in Imitation (31.5\%; RouteStick 0 of 50).
When both records and visual content are absent, accuracy drops to 8.3\%. Since blank inputs are not present during training, each reduction also introduces a distribution shift and provides an upper bound on the memory's contribution.

\begin{table}[t]
\centering
\footnotesize
\setlength{\tabcolsep}{3pt}
\begin{tabular}{@{}lccccc@{}}
\toprule
Test-time memory & Cnt. & Perm. & Ref. & Imit. & Avg \\
\midrule
Full & 90.5 & 94.0 & 80.5 & 78.5 & 85.9 \\
\midrule
Entity IDs permuted & 89.5 & 95.0 & 79.0 & 78.0 & 85.4 \\
Frontier goal only  & 89.5 & 92.5 & 78.0 & 78.0 & 84.5 \\
Goal records only   & 89.5 & 91.0 & 78.5 & 77.5 & 84.1 \\
Frontier re-bound   & 80.0 &  0.0 &  1.5 & 65.0 & 36.6 \\
\midrule
No records          &  3.0 & 12.0 & 21.0 & 42.5 & 19.6 \\
No percept.\ content & 54.5 & 65.5 & 72.5 & 31.5 & 56.0 \\
Neither             &  0.0 & 11.0 & 15.5 &  6.5 &  8.3 \\
\bottomrule
\end{tabular}
\caption{\textbf{Test-time memory ablation} (\ours, 1 seed,
RoboMME). Middle: records are edited. Bottom: a memory is removed;
for perceptual memory, visual content is removed but slots and
timestamps are kept.}
\label{tab:app_subst}
\end{table}

\begin{figure}[t]
  \centering
  \includegraphics[width=\linewidth]{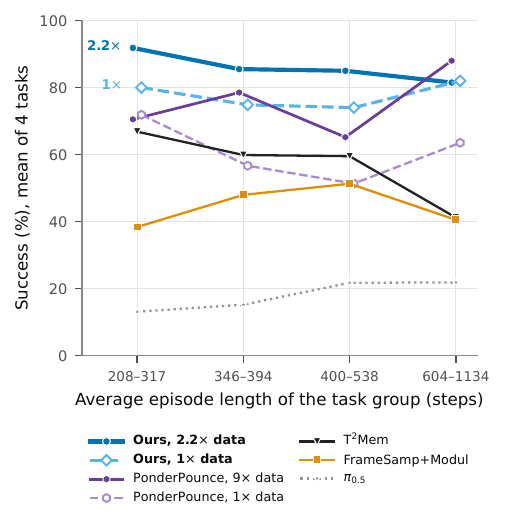}
  \caption{\textbf{RoboMME success by task length}, mean over the four tasks of each group (average lengths from RoboMME).}
  \label{fig:app_length}
\end{figure}

\paragraph{Episode length.} Fig.~\ref{fig:app_length} categorizes the 16 tasks into four groups based on average episode length. GPS-VLA consistently achieves between 81.5\% and 91.8\% across all groups. In the longest group (604--1,134 steps), GPS-VLA (2.2$\times$ data) reaches 81.5\%, below PonderPounce with 9$\times$ data (about 88\%) but well above T\textsuperscript{2}Mem (41.2\%) and FrameSamp+Modul (40.5\%).

\paragraph{Memory budget at test time.}
The memory budget at test time should match the training configuration. When the dual memory model trained with 128 frames is evaluated with 16, 32, 64, 128, 256, or all frames, it achieves 58.1, 62.0, 68.3, 86.1, 62.5, and 49.6\% on seed 7, respectively. Using fewer frames impairs motion replay and counting, while exceeding the training frame count is equally detrimental.

\section{Qualitative Results}\label{app:qualitative_results}
\subsection{Simulation Evaluation}\label{app:qual_sim}
We show representative rollouts of \ours on each simulation benchmark.

\begin{figure*}[ht]
  \centering
  \includegraphics[width=\textwidth]{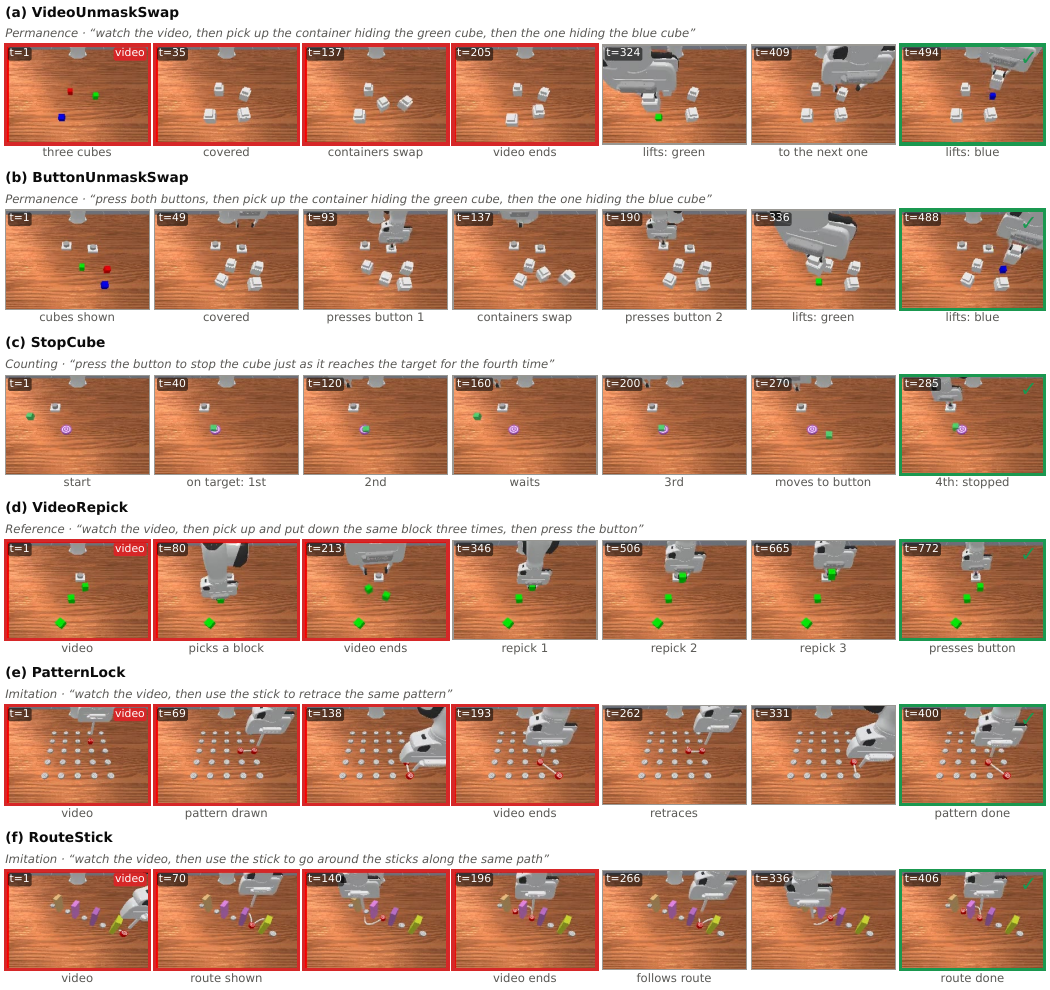}
  \caption{\textbf{RoboMME rollouts}.
  (a, b) The cubes stay hidden while their containers swap; the policy lifts the right
  containers in the instructed order. (c) It waits through three passes and presses the
  button on the fourth. (d) It repeats the pick on the block it saw in the video three times
  and then presses the button. (e, f) It retraces a pattern and a route that it saw once. Red
  frames: demonstration video; green frame: task completed.}
  \label{fig:qual_robomme}
\end{figure*}

\paragraph{RoboMME.}
\cref{fig:qual_robomme} shows six rollouts that cover the four memory suites: tracking a hidden cube while its container moves, counting passes before pressing a button, repeating a demonstrated pick, and retracing a pattern and a route seen once in a video.

\begin{figure*}[t]
  \centering
  \includegraphics[width=\textwidth]{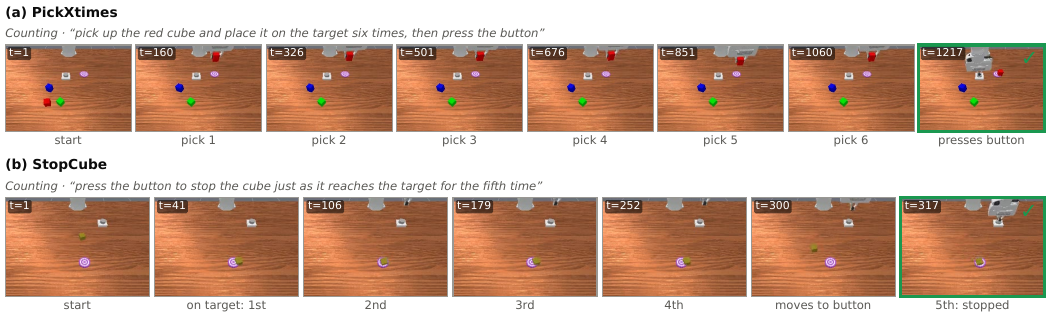}
  \caption{\textbf{RoboMME-Plus rollouts} (zero-shot, RoboMME trained checkpoint). Two counting episodes that \ours solves
  under the benchmark's distribution shifts. (a) Six pick-and-place cycles, then the button. (b) The button is pressed as
  the cube reaches the target for the fifth time. Counting is the task where \ours is furthest ahead: 7.8\% against at
  most 3.0\% for the other methods, which report suite averages only (\cref{fig:benchmarks}b). However, absolute success rate is still low.}
  \label{fig:qual_plus}
  \end{figure*}

\paragraph{RoboMME-Plus.}
\cref{fig:qual_plus} shows two counting episodes that the RoboMME checkpoint solves zero-shot under the benchmark's distribution shifts, although absolute success on this benchmark remains low (for all models on the benchmark leaderboard, but currently we have the best result among all). But it shows VLA limitations, and we aim to tackle this in future work.

\begin{figure*}[t]
  \centering
  \includegraphics[width=\textwidth]{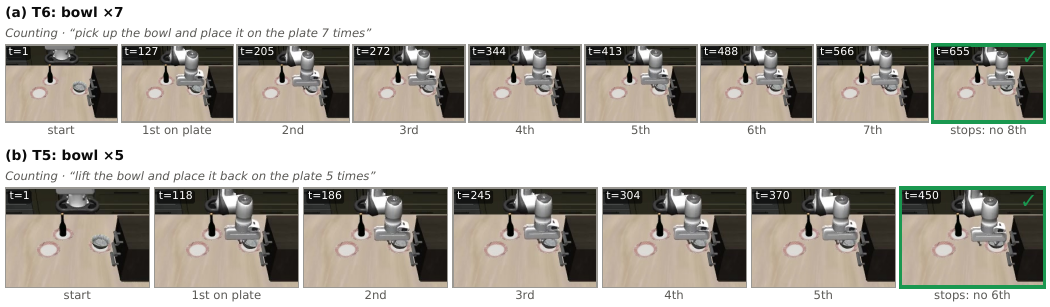}
  \caption{\textbf{LIBERO-Mem rollouts} (unseen initial states). The robot must place the bowl on the plate (a) seven   times or (b) five times and then stop. The scene looks the same after every placement, so the robot has to remember how   many it has done. The label under each frame gives the count so far.} 
  \label{fig:qual_liberomem}
  \end{figure*}

\paragraph{LIBERO-Mem.}
\cref{fig:qual_liberomem} shows two repeated pick-and-place tasks from unseen initial states, where the scene looks the same after every placement and the count has to come from memory.

\begin{figure*}[t]
  \centering
  \includegraphics[width=\textwidth]{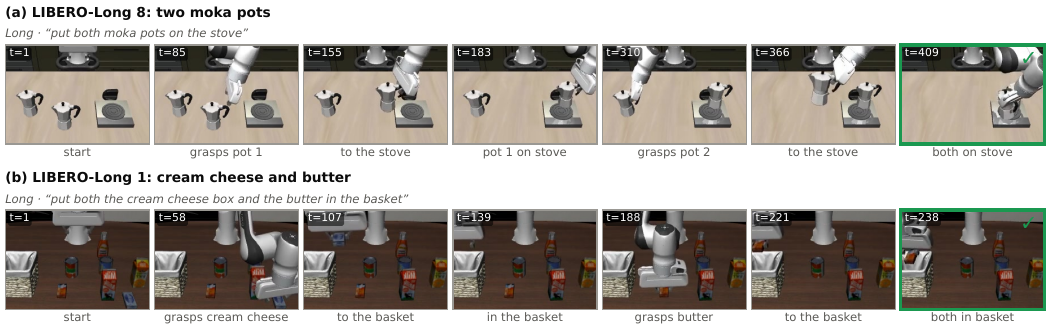}
  \caption{\textbf{LIBERO-Long rollouts}. (a) The two moka pots look the
  same; after the first is on the stove, the policy must still fetch the other. This is the hardest LIBERO-Long task for
  our model. (b) Two objects go into the basket one after the other.}
  \label{fig:qual_libero}
  \end{figure*}

\paragraph{LIBERO.}
\cref{fig:qual_libero} shows two LIBERO-Long rollouts, including the task with two identical moka pots, which is the hardest LIBERO-Long task for our model.

\section{Limitations and Broader Impact}\label{app:limits}

The perceptual memory keeps 128 uniformly sampled frames, so the gap between kept frames grows with episode length and a
  brief event can fall between two of them. We do not observe this on RoboMME (81.5--91.8\% across task-length groups,
  \cref{fig:app_length}), but the budget is fixed at training, and serving more frames lowers success. The Writer is symbolic, so it inherit symbolic module limitations and it assumes known object colours and per-task plan templates, so a new task family needs new recognizers, and it
  is the main source of memory errors. When it binds a cube to the wrong container after a swap, the policy follows the wrong
  record, because nothing checks the records against the visual history; a learned Writer and a consistency check between the
  two memories are natural next steps. Under the visual shifts of RoboMME-Plus, zero-shot success falls to 4.3\%, and precise manipulation remains hard even with a correct memory: 64 of the 70 InsertPeg
  failures run out of time without a wrong choice. The perceptual memory is opaque, but the records can be read and edited during
  execution: the policy follows a re-bound frontier goal (\cref{tab:app_subst}), so a natural-language view of the records
  could let a person inspect and correct its task state. Memory also stores facts about the robot's surroundings, which
  raises privacy questions in homes, and a policy that follows a wrong record does so confidently, so deployments near people
  need safeguards beyond the policy. Both memories are episode-local and are not exposed in a human-readable form; a natural-language summary of the records would make the policy's state easier to inspect and to correct during execution. However, during training, a natural-language summary can cause VLAs to learn textual shortcuts and cause failure during deployment.

\clearpage
\makeatletter\global\@colroom\@colht \global\vsize\@colroom\makeatother
{
    \small
    \makeatletter
    \xdef\GPS@mainrefs{\the\c@NAT@ctr}%
    \patchcmd{\thebibliography}
      {\global\c@NAT@ctr\z@}
      {}
      {}{}%
    \let\GPS@sloppy\sloppy
    \def\sloppy{\let\sloppy\GPS@sloppy\sloppy\global\c@NAT@ctr=\GPS@mainrefs\relax}%
    \let\GPS@bibitem\bibitem
    \def\bibitem{\global\c@NAT@ctr=\GPS@mainrefs\relax\let\bibitem\GPS@bibitem\bibitem}%
    \AtBeginEnvironment{thebibliography}{\let\@auxout\@mainaux}%
    \makeatother
    \bibliographystyleApp{ieeenat_fullname}
    \bibliographyApp{main}
}

\end{document}